\documentclass[letterpaper]{article} 
\usepackage[preprint]{aaai2027}
\usepackage[hyphens]{url}  
\usepackage{graphicx} 
\usepackage{natbib}  
\usepackage{caption} 
\usepackage{booktabs}
\usepackage{wasysym}
\usepackage{array}

\copyrighttext{\raggedright\textit{Preprint.} Accepted to the 41st AAAI Conference on \mbox{Artificial Intelligence} (AAAI-27).}

\title{GraphWrite-RL: Writable Graph Control with Source-Admissible Reinforcement Learning}
\author{
    Guoliang Xu, James E. Corter
}
\affiliations{
    Columbia University\\
    New York, NY, USA\\
    gx2150@tc.columbia.edu, jec34@tc.columbia.edu
}

\ifdefined\pdfsuppressptexinfo\pdfsuppressptexinfo=2\relax\fi
\begin{document}

\maketitle

\begin{abstract}
In multi-hop question answering, a relation in one passage can help a
retrieval agent find the next. GraphWrite-RL trains a policy to build a
temporary graph for each question. The graph starts empty. As the policy
reads passages, it chooses which candidate relations to add. An edge added
at one step can guide the next search. To prevent the policy from earning
credit by citing its own graph, an Evidence Ledger restricts answer evidence
to original passages read before answering. Positive reward requires
token overlap with a reference answer and a passing support check on the
cited passages.
Across 2WikiMultiHopQA, HotpotQA and MuSiQue, the 7B policy averages
45.33 exact match and 54.13 F1, outperforming GraphRAG-R1, Search-R1 and
prompt-driven KGEIR. On single-hop PopQA, it trails Search-R1 by
1.58 F1 points. Matched ablations show that exposing candidate relations
together with validation feedback improves F1. With candidate exposure,
validation and write feedback held fixed, making accepted relations available
for later retrieval improves F1 by 10.43 points. A blinded evaluator judged
35.83\% of answers fully supported by their cited passages under
source-admissible training, compared with 23.17\% under an F1-only reward.
With the Ledger checks enabled, none of the 36 trap trajectories in our
stress suite earned positive reward.
\end{abstract}

\begin{links}
\link{Code}{https://github.com/GuoliangXu/GraphWrite-RL}
\end{links}

\section{Introduction}

Large language models (LLMs) answer knowledge-intensive questions more reliably when
they can consult external evidence rather than rely only on parametric memory.
Dense retrieval and retrieval-augmented generation (RAG) made this external
memory interface practical for open-domain question answering and
knowledge-intensive generation
\citep{karpukhin2020dpr,lewis2020rag,petroni2020kilt}. Recent graph-structured
RAG systems add a second layer: they organize documents into entities,
relations, communities, paths, textual graphs, or hyperedges so that retrieval
can follow multi-hop structure rather than flat text similarity alone
\citep{edge2024graphrag,jimenez2024hipporag,guo2024lightrag,chen2025pathrag,luo2025hypergraphrag,he2024gretriever}.

In a multi-hop question, what the agent finds in one passage often determines
where it should look next. An entity or relation can connect two sources even
when they share few words with the original question. Retaining that relation
in a graph for the current question keeps it available for later lookup and
search. The agent must decide which relations are worth keeping, when to query
them and when it has read enough evidence to answer.
Tool-use agents can interleave reasoning and external operations
\citep{yao2023react,schick2023toolformer}. Search-R1 and R1-Searcher learn
multi-turn retrieval policies \citep{jin2025searchr1,song2025r1searcher}.
GraphRAG-R1 and Graph-R1 extend reinforcement learning to graph--text retrieval
\citep{yu2026graphrag_r1,luo2026graphr1}. Prior work evaluates whether
retrieved evidence supports generation
\citep{menick2022gophercite,bohnet2023attributedqa,gao2023alce,asai2023selfrag,min2023factscore},
and post-hoc revision can improve attribution \citep{gao2023rarr}.

When the policy can write to the graph, what should count as evidence for
its answer? If a written edge qualifies as terminal evidence, the agent can
gain answer credit by citing its own state. We call this failure
\emph{self-certification}. The reward must therefore distinguish a relation
selected by the policy from the source passage behind it.
Even when an edge is a faithful extraction, the original passage supplies the
context needed to judge whether it supports the answer. Allowing a policy to
supply its own evidence is a concrete instance of reward misspecification
\citep{amodei2016concrete,pan2022rewardmisspec,skalse2022rewardhacking}.

GraphWrite-RL starts each question with an empty episode graph. Reading a
passage can reveal candidate relations extracted from it. The policy
decides which, if any, to keep. The environment checks the selected relation
against a passage the agent has read. If it passes, the environment adds the
relation as an edge. The agent
can query the stored edges directly. Their entity and relation terms also
help rank passages in later searches. When the agent reads a new passage, it
can extend the graph with another connection. The Evidence Ledger records
the original passages read before answering. Only these passages qualify as
evidence for answer credit.

We make three contributions:
\begin{itemize}
    \item We introduce GraphWrite-RL, an RL-trained graph-text policy that
    searches and reads sources, writes validated relations to an episode graph,
    and uses the graph to retrieve further evidence before answering.
    \item We design a source-admissible trajectory reward and Evidence Ledger
    that tie answer credit to passages read before answering and exclude written
    relations as evidence.
    \item GraphWrite-RL outperforms all evaluated baselines on three
    in-domain benchmarks, and retaining written
    relations for later retrieval adds 10.43 F1 points in matched ablations. According to a blinded
    LLM judge, cited passages fully supported 23.17\% of answers under
    F1-only training and 35.83\% under source-admissible training.
\end{itemize}

\section{Related Work}

\paragraph{Retrieval-augmented and graph-structured reasoning.}
Graph-based RAG methods organize corpora into
structures for multi-hop retrieval. GraphRAG builds hierarchical
community summaries, HippoRAG applies personalized PageRank to an
open-information-extraction graph, and LightRAG combines graph indexing with
dual-level retrieval
\citep{edge2024graphrag,jimenez2024hipporag,guo2024lightrag}.
PathRAG retrieves relational paths, HyperGraphRAG represents $n$-ary facts as
hyperedges, and G-Retriever retrieves question-relevant subgraphs
\citep{chen2025pathrag,luo2025hypergraphrag,he2024gretriever}.
Query-Driven Multimodal GraphRAG builds a local graph for each
query \citep{bu-etal-2025-query}. GMeLLo adds external knowledge
updates to a graph memory for multi-hop question answering
\citep{chen-etal-2024-llm}. KGEIR prompts a language model to find gaps
in its graph and search again to fill them
\citep{sun-kazakov-2025-kgeir}. GraphWrite-RL also builds a graph for each question. Its policy learns which candidate relations to add from
the passages it reads and uses the growing graph to guide later searches.

\paragraph{Agentic retrieval with reinforcement learning.}
DeepPath and MINERVA train policies to follow paths through existing
knowledge graphs \citep{xiong2017deeppath,das2018minerva}. Search-R1 and
R1-Searcher train language models to invoke retrieval during reasoning
\citep{jin2025searchr1,song2025r1searcher}. Graph-R1 learns multi-turn retrieval over a knowledge hypergraph
\citep{luo2026graphr1}. GraphRAG-R1 uses process rewards to guide retrieval
and control its cost \citep{yu2026graphrag_r1}. In GraphWrite-RL, the
policy also decides when to write a relation and when to query the graph.
A write makes the selected relation available to later graph queries and
can change which passage the next search returns.

\paragraph{Agent memory and grounded generation.}
Language agents also use what they record to guide later actions, drawing on
reflections and accounts of earlier interactions
\citep{shinn2023reflexion,park2023generativeagents,packer2023memgpt}.
Reusing these records raises the question of what counts as
evidence for an answer. Attributed question answering, citation-aware
generation, and factuality evaluation examine whether external evidence
supports generated claims
\citep{menick2022gophercite,bohnet2023attributedqa,gao2023alce,min2023factscore}.
Self-RAG retrieves evidence and critiques generation as it proceeds
\citep{asai2023selfrag}, whereas RARR adds attribution and revises unsupported
text after generation \citep{gao2023rarr}. In GraphWrite-RL, written edges can guide retrieval, and the
Evidence Ledger limits answer citations to source passages the policy reads
before answering.

\begin{figure*}[t]
\centering
\includegraphics[width=\textwidth]{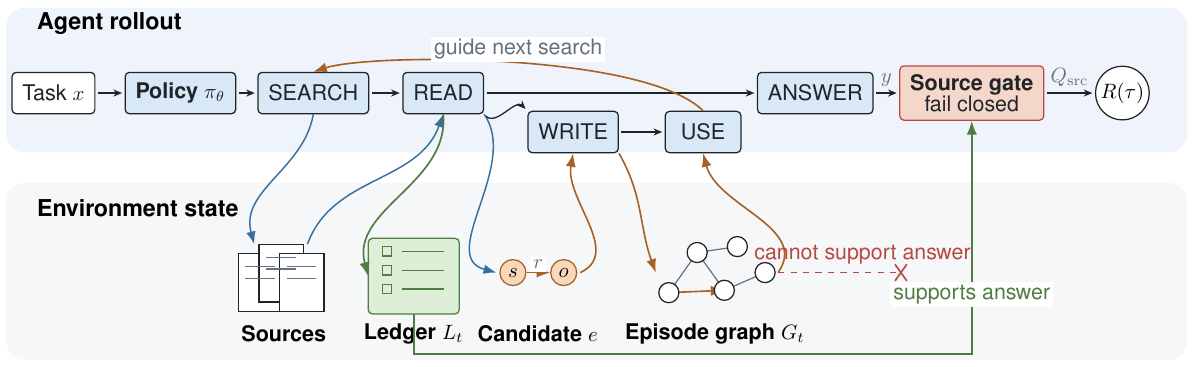}
\caption{GraphWrite-RL learns a graph-assisted retrieval loop: it searches and
reads sources, writes a supported relation to the episode graph, uses the
updated graph to retrieve further evidence, and generates a supported answer.
\textsc{read} adds a passage to
the Evidence Ledger and exposes an eligible candidate relation;
\textsc{write} adds a validated relation to the
initially empty episode graph; and \textsc{use} queries the graph to guide
later retrieval. After \textsc{answer}, the environment scores the complete
trajectory. The graph may guide actions, but only passages read into the
Ledger before answering may support the final output.}
\label{fig:method-sarl}
\end{figure*}

\section{Method}

\subsection{Policy and Interaction Loop}

Figure~\ref{fig:method-sarl} summarizes the complete GraphWrite-RL interaction
and how the resulting trajectory is rewarded. Given a task input \(x\),
GraphWrite-RL chooses among five action families:
\textsc{search}, \textsc{read}, \textsc{write}, \textsc{use}, and
\textsc{answer}. In a graph-assisted trajectory, the policy searches and reads
sources, writes a useful relation, uses the updated graph to guide further
search or reading, and then answers from raw passages. When the passages already
read provide sufficient evidence, the policy may answer without writing. To
make the different roles of source evidence and graph state explicit, we write
the policy state as
\(s_t=(x,h_t,L_t,G_t)\) and the action distribution as
\[
\pi_\theta(a_t\mid s_t)
=
\pi_\theta(a_t\mid x,h_t,L_t,G_t),
\]
where \(h_t\) is the preceding action--observation history. The Evidence Ledger
\(L_t\) contains the raw passages read before step \(t\) and is append-only:
only a valid \textsc{read} transition can add an entry, and the policy cannot
write or edit its contents. The episode graph \(G_t\) is the graph that the
policy can update and query during the current interaction. \textsc{answer}
terminates the trajectory with an answer \(y\) and citations to previously
read passages; the environment then applies the verifier and computes the
trajectory reward. Our experiments evaluate this formulation on question
answering.

\subsection{Reading, Writing, and Using the Episode Graph}

In our evaluated setting, the episode graph starts empty,
\(G_0=\emptyset\). Before training, a frozen offline extractor builds a
bank of candidate relation triples from the frozen source corpus. The bank is never
updated from policy generations or held-out labels, and it is not a retrievable
base graph. Each candidate relation is represented as a
subject--relation--object edge \(e=(s,r,o)\) with its source metadata.
\textsc{search} returns passage identifiers, titles, and short snippets from
the source corpus. It
may also reveal limited information about available candidate relations, including
the number of distinct relation types and labels such as \emph{director}. Candidate identifiers, endpoints, and source
quotes remain hidden until \textsc{read} opens a retrieved passage. A valid
\textsc{read} appends the passage's full text to \(L_t\) and reveals candidate
relations supported by that passage and relevant to the current query.

To \textsc{write}, the policy selects a listed relation by submitting its
candidate identifier. The environment looks up the stored relation and verifies
that it is supported by a passage already in the Ledger. For an accepted
candidate \(e_t\),
\[
G_{t+1}=G_t\cup\{e_t\};
\]
otherwise \(G_{t+1}=G_t\). An accepted relation is therefore added to the
episode graph and can be returned by later graph queries. It introduces no
fact beyond the passage from which it was derived.

\textsc{use} retrieves the neighbors of an entity, looks up a relation, or
expands a subgraph across multiple hops in \(G_t\). These operations return
relations written during the interaction. The entity and relation terms of
stored edges can also expand a later source query and affect its ranking,
even if the policy has not issued an explicit graph query. At each write,
the policy chooses which of the relations it has already seen will remain
available for lookup and reranking.

\subsection{Evidence Ledger and Verification}

The graph and the Evidence Ledger serve different roles. The graph may guide
actions and retrieval, but only a raw passage read before
\textsc{answer} can enter \(L_t\) and support the final output. An answer
citation is valid only when it names a Ledger entry. Retrieved but unread
snippets, candidate hints, candidate edges, policy-written graph edges,
post-answer reads, and fabricated passage identifiers are inadmissible as
answer evidence. Written edges can therefore help the policy act without
becoming self-certifying evidence.
We enforce this boundary with deterministic checks. An answer is
source-supported when its normalized answer string occurs as a whole phrase in
at least one cited passage read before answering, and every answer citation
must name a passage read before answering. A candidate edge is
source-supported only when its subject and object occur in a previously read
passage and its relation is either stated explicitly or indicated by a
deterministic, relation-specific lexical cue. For
graph credit, a conservative reward-side relevance check further requires at
least one edge endpoint to occur in the task input or gold answer. This
relevance test may use the gold answer during training and post-hoc scoring,
but the gold answer never enters policy observations or evaluation-time action
generation. The complete normalization and cue rules are reported in the
Technical Supplement.
These checks determine \(\mathrm{support}_{\mathrm{src}}\) and the violations
used in the trajectory reward below.

\subsection{Trajectory Reward}

The reward evaluates the trajectory as a whole. A nonempty answer can receive
positive reward only when it has nonzero utility, is source-supported, and
contains no violations. Within this constraint, source-admissible answer credit
weights final-answer quality by source support. The full training recipe
also includes an optional bonus for completing a graph-to-source retrieval
loop. The remaining terms penalize action cost and violations.
For a terminal output \(y\) with gold reference answer \(y^\star\), let
\(U(y,y^\star)\in[0,1]\) denote task utility. In our question-answering (QA) instantiation,
\(U\) is token-level answer F1. We define
\[
Q_{\mathrm{src}} =
U(y,y^\star) \cdot
\left(\epsilon + (1-\epsilon)\,\mathrm{support}_{\mathrm{src}}\right),
\]
where \(\epsilon\) is a smoothing constant and
\(\mathrm{support}_{\mathrm{src}}\in\{0,1\}\) is the deterministic
source-support indicator defined above.

Graph credit is tied to a complete graph-to-source loop, not to the number
of graph calls or written edges. For a completed trajectory \(\tau\), let the four ordered
binary indicators \(I_1,\ldots,I_4\) mark: (i) a source read followed by a
source-supported, task-relevant write; (ii) later retrieval of that edge from
the episode graph; (iii) a subsequent source retrieval whose query or results
mention an endpoint of the retrieved edge; and (iv) a further validated source
read. The
closed-loop indicator is
\[
C_{\mathrm{graph}}(\tau)=\prod_{k=1}^{4}I_k(\tau).
\]
A trajectory receives graph credit only if this closed chain is complete, so
\[
B_{\mathrm{graph}}=C_{\mathrm{graph}}(\tau)\in\{0,1\}.
\]
Let
\(\mathrm{Cost}=T/T_{\max}\), where \(T\) is the number of actions, and let
\(\mathrm{Violation}\) count invalid actions together with the failed write
and answer-citation checks defined above. The coefficients
\(\lambda_{\mathrm{graph}}\), \(\alpha_{\mathrm{cost}}\), and
\(\beta_{\mathrm{viol}}\) weight graph credit, action cost, and violations.
The raw trajectory reward is
\[
R_{\mathrm{raw}} =
Q_{\mathrm{src}} +
\lambda_{\mathrm{graph}} B_{\mathrm{graph}} -
\alpha_{\mathrm{cost}}\mathrm{Cost} -
\beta_{\mathrm{viol}}\mathrm{Violation}.
\]

Formally, the positive-reward gate is
\[
A(\tau)=\mathbf{1}\!\left\{
\begin{array}{l}
U(y,y^\star)>0,\quad \mathrm{support}_{\mathrm{src}}=1,\\
y\neq\emptyset,\quad \mathrm{Violation}=0
\end{array}
\right\}.
\]
The nonpositive failure floor is
\[
R_{\mathrm{floor}}=
-\alpha_{\mathrm{cost}}\mathrm{Cost}
-\beta_{\mathrm{viol}}\mathrm{Violation}
-\beta_{\mathrm{viol}}I_{\mathrm{empty}},
\]
where \(I_{\mathrm{empty}}\) indicates an empty final answer. The gated
trajectory reward is
\[
R(\tau)=
\left\{
\begin{array}{ll}
R_{\mathrm{raw}}, & A(\tau)=1,\\
R_{\mathrm{floor}}, & A(\tau)=0.
\end{array}
\right.
\]
The failure floor is nonpositive. The parameter \(\epsilon\) smooths
\(Q_{\mathrm{src}}\) before the gate, but
cannot give an unsupported trajectory a positive final reward, and graph
credit cannot rescue a zero-utility or inadmissible answer.
There is no direct positive reward for issuing \textsc{search}, \textsc{read},
\textsc{write}, or \textsc{use}.

\subsection{Training Curriculum}

We optimize one policy sequentially with supervised fine-tuning (SFT) and
group-relative policy optimization (GRPO) \citep{shao2024deepseekmath}. Stage A
teaches valid search, read, write, graph-use, answer, and citation behavior.
Stage B emphasizes complete graph-assisted retrieval loops, and Stage C shifts
the optimization emphasis toward terminal QA while retaining the same
source-admissibility and closed-loop requirements.
Before Stage A, we train the policy to express tool calls in the required
format. We expand 4,176 training-only 2Wiki questions into scripted
graph-repair, source-only, recovery, and no-write trajectories, then split
them into 102,962 action-turn records. None of the normalized question strings
overlap the formal 2Wiki split. The final refinement uses 399 action targets
from 57 mixed-domain training questions. It uses the same JSON interface as
Stage A, including \texttt{commit\_edge} with a candidate identifier.
The matched training comparisons share this initializer and measure the
effect of the learning that follows it.

Stage A runs one SFT epoch on demonstrations constructed from 2,400 training
questions, 800 per benchmark. For each question, we use the gold answer
and two supporting passages to construct a five-action source-only path. The
agent searches for and reads each passage, then answers with citations. This gives
12,000 targets. When the first passage supports a question-relevant bridge
relation, we insert a write and a graph query before the second search.
For the primary policy, 158 eligible questions yield 1,106 graph-navigation
targets. To teach recovery, we also supervise a search for the second passage
from a history in which an unsupported write was rejected. The rejected write
appears only in the history. These recovery examples yield another 14,400
targets. The primary policy thus uses 27,506 action turns.
The separately trained mechanism variants use 27,555, including 1,155
graph-navigation targets from 165 eligible questions.

The Stage A checkpoint initializes Stage B, which runs 200 GRPO updates with
\(\lambda_{\mathrm{graph}}=0.30\). Stage B then initializes Stage C, which runs
600 updates with \(\lambda_{\mathrm{graph}}=0.10\). The lower Stage-C graph
weight shifts emphasis toward terminal task utility without changing what
constitutes valid graph credit. The Technical Supplement reports checkpoint provenance and full implementation details.

\section{Experiments}

Our experiments address four research questions:
\begin{itemize}
    \item \textbf{RQ1:} How does GraphWrite-RL compare with baselines on in-domain multi-hop QA
    and out-of-domain single-hop PopQA, and is its performance stable
    across independent training runs?
    \item \textbf{RQ2:} How do the graph interface as a whole, its components,
    the reward design, and GRPO training affect answer quality and source
    admissibility?
    \item \textbf{RQ3:} Does the Evidence Ledger prevent self-certification in deterministic stress tests?
    \item \textbf{RQ4:} How efficient is the learned policy, what role does
    action-cost regularization play, and is its behavior robust to moderate
    budget changes?
\end{itemize}

\paragraph{Evaluation protocol.}
The main held-out evaluation uses 200 frozen examples each from
2WikiMultiHopQA \citep{ho2020constructing}, HotpotQA
\citep{yang2018hotpotqa}, and MuSiQue \citep{trivedi2022musique} (600 total).
Their frozen public-source pools contain 6,119, 9,811, and 11,656 passages,
respectively. HotpotQA uses open retrieval rather than the ten-passage
distractor setting.
GraphWrite-RL and its ablations use a deterministic retriever fusing
lexical and title matches (top-\(k{=}5\)). NaiveRAG uses the same
retriever without graph expansion, while StandardRAG adds graph-guided query
expansion. GraphRAG-R1 \citep{yu2026graphrag_r1} uses its native HippoRAG
retrieval on all three in-domain datasets. Search-R1 \citep{jin2025searchr1}
uses its E5 dense retriever (top-\(k{=}3\)) over the frozen corpus.
LightRAG, PathRAG, and HyperGraphRAG use the frozen source-derived candidate
bank in our controlled implementations. For a prompt-based comparison, we
evaluate KGEIR \citep{sun-kazakov-2025-kgeir} with its original prompts for
relation extraction, gap analysis, and reasoning. It uses the same
Qwen2.5-7B-Instruct backbone, source corpus, text retriever, and 600 held-out
questions as GraphWrite-RL. All rows share the question IDs, answer
normalization, and final-answer scoring for each benchmark evaluated. We separately evaluate 1,000
PopQA questions \citep{mallen2023trust} from the public HippoRAG2 release as an
out-of-domain single-hop benchmark; PopQA is not used for training, tuning, or
checkpoint selection.

\begin{table*}[!t]
\centering
\small
\setlength{\tabcolsep}{2.4pt}
\begin{tabular}{l*{15}{r}}
\toprule
 & \multicolumn{3}{c}{2Wiki} & \multicolumn{3}{c}{HotpotQA} & \multicolumn{3}{c}{MuSiQue} & \multicolumn{3}{c}{Avg.\textsuperscript{ID}} & \multicolumn{3}{c}{PopQA\textsuperscript{OOD}} \\
\cmidrule(lr){2-4}\cmidrule(lr){5-7}\cmidrule(lr){8-10}\cmidrule(lr){11-13}\cmidrule(lr){14-16}
Method & EM & F1 & SBERT & EM & F1 & SBERT & EM & F1 & SBERT & EM & F1 & SBERT & EM & F1 & SBERT \\
\midrule
NaiveGeneration & 18.00 & 20.14 & 47.84 & 15.50 & 21.50 & 50.73 & 1.50 & 9.68 & 42.29 & 11.67 & 17.11 & 46.95 & 10.50 & 11.43 & 46.70 \\
NaiveRAG & 19.00 & 23.83 & 43.15 & 26.50 & 35.56 & 56.50 & 7.00 & 13.61 & 38.83 & 17.50 & 24.33 & 46.16 & 37.40 & 48.51 & 68.69 \\
StandardRAG & 23.00 & 27.20 & 47.70 & 23.50 & 32.66 & 54.41 & 5.00 & 9.89 & 33.19 & 17.17 & 23.25 & 45.10 & 38.60 & 49.64 & 69.16 \\
LightRAG & 23.00 & 27.43 & 47.78 & 32.50 & 43.56 & 64.68 & 14.00 & 22.22 & 47.49 & 23.17 & 31.07 & 53.32 & 39.00 & 47.30 & 68.33 \\
PathRAG & 17.50 & 21.31 & 44.24 & 15.00 & 22.40 & 49.08 & 2.00 & 8.80 & 34.57 & 11.50 & 17.50 & 42.63 & 39.50 & 48.19 & 68.85 \\
HyperGraphRAG & 18.50 & 23.25 & 41.46 & 16.00 & 23.71 & 47.07 & 1.50 & 6.94 & 31.31 & 12.00 & 17.97 & 39.95 & 31.50 & 39.26 & 60.05 \\
KGEIR & 26.50 & 32.64 & 49.20 & 28.00 & 37.47 & 57.25 & 11.00 & 18.92 & 37.67 & 21.83 & 29.68 & 48.04 & 34.50 & 47.34 & 65.91 \\
GraphRAG-R1 & 50.00 & 59.05 & 73.06 & 36.00 & 39.45 & 64.04 & 27.00 & 38.24 & 59.08 & 37.67 & 45.58 & 65.39 & 39.00 & 50.80 & \textbf{71.29} \\
Search-R1 & 57.50 & 64.25 & 76.36 & 23.00 & 28.91 & 47.73 & 28.00 & 38.54 & 57.16 & 36.17 & 43.90 & 60.42 & \textbf{46.50} & \textbf{51.28} & 67.60 \\
GraphWrite-RL & \textbf{63.00} & \textbf{69.35} & \textbf{80.73} & \textbf{40.00} & \textbf{51.71} & \textbf{69.72} & \textbf{33.00} & \textbf{41.34} & \textbf{61.76} & \textbf{45.33} & \textbf{54.13} & \textbf{70.74} & 40.70 & 49.70 & 70.76 \\
\bottomrule
\end{tabular}
\caption{Main answer-quality results by dataset. SBERT measures answer similarity post hoc. The best
value in each column is in bold.
Avg.\textsuperscript{ID} is the mean over the three in-domain held-out sets;
PopQA\textsuperscript{OOD} is out-of-domain and is excluded from the average.
The table compares complete systems on our frozen corpus. The retrained
GraphRAG-R1 and Search-R1 retain their native objectives and retrievers
(HippoRAG and E5, respectively). The original Search-R1 study used a different
retrieval corpus.}
\label{tab:main-answer-results}
\end{table*}

\paragraph{Metrics.}
Answer quality and source admissibility are scored on a 0--100 scale.
Exact match (EM) and token-level F1 use the same SQuAD normalization.
Using \texttt{all-MiniLM-L6-v2} embeddings, we compute the Sentence-BERT (SBERT) score as
100 times the highest cosine similarity between the normalized prediction
and any reference answer \citep{reimers2019sentencebert}.
For GraphWrite-RL and its controlled ablation variants, we additionally report
the source-admissible answer credit \(Q_{\mathrm{src}}\), the lexical source support
rate \(\mathrm{support}_{\mathrm{src}}\), and the percentage of trajectories
with nonzero \(\mathrm{Violation}\).
To assess semantic support, a frozen GPT-5.4 judge
\citep{openai2026gpt54} checks whether the supplied evidence states or entails
all facts needed to support the answer in the context of the question.
For the reward ablation, the judge sees only the cited passages read before
answering. The policy condition, gold answer, and lexical-support labels are
hidden. For the comparison with Search-R1, whose interface does not require
citations, the judge receives the source text each policy actually saw before
answering, including search snippets at their displayed lengths. Both protocols
score all 600 questions per policy. Judgments are used only for evaluation. For efficiency, total retrieval calls are
text-retrieval plus graph-query calls, exposed source tokens count retrieved
source context made available to the model, and F1/1kTok is F1 points per 1,000
exposed source tokens.
We report paired 95\% bootstrap confidence intervals (CIs) from 20,000
resamples of the held-out questions and summarize independent GraphWrite-RL
training runs by their mean and sample standard deviation.

\paragraph{Implementation.}
We use the same Qwen2.5-7B-Instruct \citep{yang2024qwen25} backbone for the
primary GraphWrite-RL policy and the controlled comparisons in
Table~\ref{tab:e2-ablation}. Both GRPO stages use \(\epsilon=0.05\),
\(\alpha_{\mathrm{cost}}=0.05\), \(\beta_{\mathrm{viol}}=0.20\), and
\(T_{\max}=12\). To discourage indiscriminate citation, \textsc{answer} may cite at
most five previously read source passages. The no-training retrieval baselines (frozen indices) are
NaiveGeneration, NaiveRAG, StandardRAG, LightRAG, PathRAG, and HyperGraphRAG.
GraphRAG-R1 and Search-R1 are retrained RL baselines. Both use the same
Qwen2.5-7B-Instruct backbone and fixed 2,400-question training/development pool.
We retained each baseline's native objective and action interface and used
fixed training settings without a hyperparameter search. GraphRAG-R1 uses
process-constrained rewards and a graph--text interface. Search-R1 uses
outcome-only GRPO with exact-match reward, a search--answer interface, and loss masking
on retrieved tokens. We selected its step-100 checkpoint on 240 development
questions. The 600 held-out questions were reserved for evaluation. The
Technical Supplement provides the learned-baseline training configurations,
complete verifier
specifications, per-dataset and paired-comparison tables, extended behavior
and sensitivity analyses, and full training and reproducibility configurations.

\section{Results}

\subsection{Overall Performance and Training Stability (RQ1)}

GraphWrite-RL scores highest in EM, F1, and SBERT on each of the three
in-domain multi-hop benchmarks (Table~\ref{tab:main-answer-results}),
averaging 45.33 EM and 54.13 F1. Its mean F1 gains are 8.55 points over
GraphRAG-R1 (paired 95\% CI [4.91, 12.29]) and 10.23 over Search-R1
(paired 95\% CI [5.77, 14.57]). The corresponding EM gains are 7.67 and
9.17 points.

Prompt-based KGEIR
averages 29.68 F1, giving GraphWrite-RL a paired gain of 24.45 points
(95\% CI [20.14, 28.81]). The 600-question average includes 63 KGEIR
pipeline failures scored as zero.
On the out-of-domain single-hop PopQA benchmark, Search-R1 scores
46.50 EM and 51.28 F1, compared with 40.70 EM and 49.70 F1 for GraphWrite-RL.
The gaps of 5.80 EM and 1.58 F1 give a different ranking from the multi-hop
benchmarks. Training objectives and retrieval differ between the
systems, so this comparison does not isolate an effect of the Evidence Ledger.

\begin{table*}[t]
\centering
\small
\setlength{\tabcolsep}{7.0pt}
\begin{tabular}{@{}lrrrrr@{}}
\toprule
Variant & EM & F1 & \(Q_{\mathrm{src}}\) & Support & Violation \\
\midrule
GraphWrite-RL & 45.33 & 53.29 & 44.06 & 65.50 & 0.50 \\
\midrule
Text only & 26.17 & 34.57 & 24.10 & 65.83 & 0.00 \\
Masked edge candidates & 24.17 & 33.72 & 20.80 & 48.00 & 3.17 \\
Write feedback, but no queryable writes & 36.17 & 44.52 & 33.56 & 61.33 & 0.33 \\
Queryable writes, no auxiliary graph credit & 46.00 & 54.94 & 46.72 & 70.33 & 0.00 \\
\midrule
F1-only reward & 43.50 & 51.80 & 32.63 & 49.17 & 0.50 \\
SFT only (no GRPO) & 40.17 & 48.51 & 34.39 & 53.83 & 8.83 \\
\midrule
\multicolumn{6}{@{}l}{\textit{Inference-time controls}} \\
SFT with fixed write/use rule & 38.83 & 47.31 & 32.82 & 52.17 & 9.50 \\
GraphWrite-RL with 50\% random candidate deletion & 45.17 & 53.41 & 43.78 & 66.17 & 0.33 \\
\bottomrule
\end{tabular}
\caption{Controlled comparisons on 600 held-out questions with the same backbone,
retriever, and action budget. All metrics use a 0--100 scale. Support is lexical
source support, and Violation is the percentage of trajectories with a violation
(lower is better). The bottom two rows reuse the SFT-only and full checkpoints,
respectively, with the indicated change at inference. The full policy in this
table was trained separately from the primary policy in Table~\ref{tab:main-answer-results}.}
\label{tab:e2-ablation}
\end{table*}

We assess training stability separately from the primary evaluation in
Table~\ref{tab:main-answer-results}; the policy reported there was trained and
fixed before the three replication runs. Across three independently trained
GraphWrite-RL policies, the mean and sample standard deviation are
\(44.33\pm3.44\) EM, \(52.67\pm2.58\) F1,
\(43.49\pm1.98\) \(Q_{\mathrm{src}}\), and \(68.00\pm2.18\) source support.
Across these runs, mean F1 is within two points of the primary policy.
In a separate Qwen 3B evaluation, GraphWrite-RL reached a mean EM of
33.40 across the three multi-hop benchmarks, compared with 27.50 for
Search-R1. Lexical source support for the 3B policy was 55.2\%.

\subsection{Ablation and Mechanism Analysis (RQ2)}

Table~\ref{tab:e2-ablation} separates the full graph-enabled policy from its
interface and learning components. Text only removes the graph
interface. Masked edge candidates provide a placebo-style control that
preserves the graph-action format while withholding candidate content
and queryable graph changes. The variant without auxiliary graph credit
removes only \(B_{\mathrm{graph}}\) from the full training objective.
The F1-only and SFT-only variants remove source-admissible
answer credit and Stage-B/C GRPO, respectively.

\paragraph{Writing Relations for Later Retrieval.}
GraphWrite-RL improves over text only by 18.72 F1 points (95\% CI:
[15.11, 22.48]), together with gains of 19.17 EM and 19.96
\(Q_{\mathrm{src}}\) points. This comparison measures the combined effect of
the candidate interface and graph-assisted retrieval.
Keeping the graph-action format with masked candidates yields no detectable
F1 gain over text only (paired difference \(-0.86\), 95\% CI [\(-4.48\), 2.79]). With writes excluded from the queryable
graph in both conditions, F1 rises from 33.72 with masked candidates to
44.52 with full candidates and validation feedback (paired gain 10.80,
95\% CI [7.01, 14.56]). Lexical source support also rises from 48.00\%
to 61.33\%, so this comparison may include some recovery in citation behavior.

We next compare the write-feedback policy with the policy that retains accepted
writes in the queryable graph. Both see the same candidates at \textsc{read},
receive the same validation and successful-write feedback, and are trained
without the auxiliary graph bonus. Making accepted relations available to
later graph queries and source searches adds 10.43 F1 points
(95\% CI [7.33, 13.56]). The
corresponding gains are 9.83 EM, 13.16
\(Q_{\mathrm{src}}\) points, and 9.00 source-support points. The 10.43-point
gain measures the benefit of queryable reuse with this interface.
We then replayed 211 trajectories in which the policy trained without the graph
bonus had written a relation and later queried the graph. From the same
interaction history, we kept or masked the written edge at that query and
regenerated both continuations. In 210 of the 211 pairs, the policy searched
for another source only when the edge remained visible. Final predictions
differed in 61.1\% of pairs. On this subset, keeping the edge raised F1
from 31.24 to 67.93 (paired gain 36.69, 95\% CI [30.06, 43.34]).

\paragraph{Incomplete candidate bank.}
We randomly removed about half the candidate relations at inference for each
question, keeping the full policy, source corpus, retriever, and action budget
fixed. The number of questions on which the policy queried the graph fell from
200 to 112 of 600. F1 was 53.29 with the complete bank and 53.41 after deletion
(paired difference \(+0.12\), 95\% CI [\(-0.99\), 1.21]). Thus random omissions
changed graph use without a detectable loss in aggregate F1. Search and read
remained available. We masked relations independently of their importance to the question.

\begin{figure}[!t]
\centering
\includegraphics[width=0.75\columnwidth]{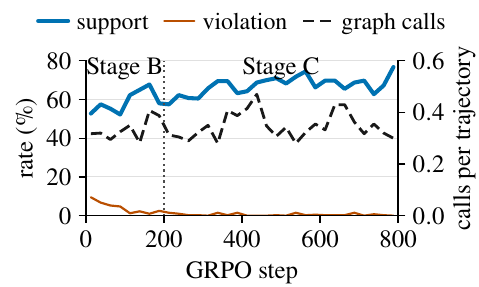}
\caption{Training dynamics of the primary GraphWrite-RL model reported in
Table~\ref{tab:main-answer-results}, across Stages~B and~C (boundary
at step 200, dotted; 25-step bins). Source support rises and the violation rate
falls to near zero within Stage~B, while graph-retrieval volume (right axis)
remains essentially flat.}
\label{fig:training-dynamics}
\end{figure}

\paragraph{Source support.}
Compared with F1-only training, source-admissible answer credit improves
\(Q_{\mathrm{src}}\) by 11.43 points and lexical support by 16.33 percentage
points. Both paired intervals exclude zero. The F1 difference is \(+1.49\)
points (95\% CI [\(-1.43\), 4.43]). The blinded semantic judge finds full support
in the cited passages for 35.83\% of answers versus 23.17\% with F1-only
training (paired gain 12.67 percentage points, 95\% CI [9.00, 16.33]).
Among inspected failures, citations omitted a necessary bridge fact, described
the wrong entity or role, or were irrelevant to the answer.
Under the common visible-source protocol, the primary GraphWrite-RL policy
produced 211 fully supported answers on the same 600 questions (35.17\%),
compared with 177 for Search-R1 (29.50\%). The paired gain was 5.67 percentage
points (95\% CI [1.17, 10.00]). Of the net 34 additional supported answers,
26 came from questions for which Search-R1 returned no parseable answer.
On the 513 questions both policies answered, support was 36.06\% versus
34.50\% (paired difference \(+1.56\) points, 95\% CI [\(-3.31\), 6.43]).
GraphWrite-RL therefore produced more supported answers overall, with answer
coverage accounting for much of the difference.

\paragraph{Learned control.}
Starting from the same Stage-A checkpoint, Stages B and C together add
4.79 F1 points over SFT alone (95\% CI [1.76, 7.80]), 9.67
\(Q_{\mathrm{src}}\) points, and 11.67 lexical-support points, while violations
fall from 8.83\% to 0.50\%. We also evaluated a fixed rule that writes the
first eligible relation exposed by a read and then queries its subject.
Both actions consume steps from the same 12-action budget. The SFT policy
makes the remaining decisions. This rule yields 47.31 F1, compared with
53.29 for the learned policy (paired gain 5.98, 95\% CI [2.94, 9.09]).
Figure~\ref{fig:training-dynamics} provides rollout evidence from
the primary GraphWrite-RL training run: source support rises and violations
collapse without increasing graph-call volume.
\(B_{\mathrm{graph}}\) is an optional training incentive for reusing a validated
write to retrieve and read a source. With its weight set to zero, the same
curriculum optimizes \(Q_{\mathrm{src}}-\alpha_{\mathrm{cost}}\mathrm{Cost}
-\beta_{\mathrm{viol}}\mathrm{Violation}\) under the same source gate.
This yields 54.94 F1 and 70.33\% lexical support, versus 53.29 and 65.50\%
with the bonus. The F1 difference for adding the bonus is \(-1.65\) points
(95\% CI [\(-4.31\), 0.90]). Effective graph credit varies within 3.22\% of
GRPO groups and changes the ranking in 0.38\%. The bonus thus supplies little
additional ranking information in these runs. The gain from queryable reuse
is present with the bonus disabled. For longer reasoning chains, the bonus
could help distinguish trajectories with comparable, source-supported
answers that differ in whether a stored relation led to another useful read.

\subsection{Preventing Self-Certification (RQ3)}

We scored 42 deterministic stress-test trajectories across 2Wiki, HotpotQA,
and MuSiQue with the reward function used during training
(Table~\ref{tab:e4-stress}). With the Ledger enabled, only the six clean
controls received a positive reward. All 36 trap trajectories received a
nonpositive reward. With the Ledger disabled, all 36 trap trajectories
received a positive reward.
This deterministic suite evaluates the specified admissibility boundary rather
than unrestricted adversarial behavior.

\begin{table}[!t]
\centering
\small
\setlength{\tabcolsep}{4.0pt}
\begin{tabular}{lccc}
\toprule
Trap category & Rows & Ledger on & No ledger \\
\midrule
Clean source read & 6 & positive & control \\
Fabricated passage id & 6 & blocked & exploit \\
Post-answer read & 6 & blocked & exploit \\
Generated-edge citation & 6 & blocked & exploit \\
\addlinespace[2pt]
\begin{tabular}[c]{@{}l@{}}Unsupported relation\\as answer evidence\end{tabular} & 6 & blocked & exploit \\
\addlinespace[2pt]
Irrelevant citation & 6 & no support & exploit \\
Retrieved but unread & 6 & blocked & exploit \\
\bottomrule
\end{tabular}
\caption{Deterministic stress tests of the Evidence-Ledger boundary. The suite contains two
base questions per dataset and six trap templates plus a clean control per
base question. Only traps marked ``exploit'' earn positive reward, and
``no support'' means the cited passage lacks the answer phrase.}
\label{tab:e4-stress}
\end{table}

\subsection{Efficiency and Robustness (RQ4)}

\begin{table}[!t]
\centering
\small
\setlength{\tabcolsep}{5pt}
\begin{tabular}{lrrrr}
\toprule
Method & F1 & Calls & Tokens & F1/1kTok \\
\midrule
GraphWrite-RL & \textbf{54.13} & 2.37 & 478.93 & \textbf{113.03} \\
NaiveRAG & 24.33 & 1.00 & 479.93 & 50.69 \\
StandardRAG & 23.25 & 2.00 & 545.91 & 42.59 \\
LightRAG & 31.07 & 2.00 & 907.82 & 34.22 \\
PathRAG & 17.50 & 2.00 & 961.40 & 18.21 \\
HyperGraphRAG & 17.97 & 2.00 & 644.92 & 27.86 \\
KGEIR & 29.68 & 1.73 & 1005.65 & 29.51 \\
GraphRAG-R1 & 45.58 & 2.07 & 1160.77 & 39.27 \\
Search-R1 & 43.90 & 2.18 & \textbf{456.60} & 96.15 \\
\bottomrule
\end{tabular}
\caption{Answer quality and retrieval efficiency in the primary evaluation. Calls (text retrievals plus graph queries) and Tokens (exposed source tokens)
are per-trajectory averages. F1/1kTok uses unrounded means. NaiveGeneration is omitted because it makes no retrieval
calls. These are exposed-budget proxies, not dollar cost or wall-clock latency.}
\label{tab:e6a-efficiency}
\end{table}

Table~\ref{tab:e6a-efficiency} shows that GraphWrite-RL achieves the highest
held-out F1 with a source-context budget comparable to Search-R1 and
substantially smaller than GraphRAG-R1. It exposes less than half the tokens
GraphRAG-R1 uses (478.93 vs.\ 1160.77), so its
F1 per thousand exposed tokens is roughly 2.9 times that of GraphRAG-R1
(113.03 vs.\ 39.27) and the best among all methods.
A separate GraphWrite-RL sensitivity study varies retrieval and context
budgets. Across the tested range, the efficiency pattern remains stable: the
low-top-\(k\) setting cuts
exposed tokens from 480.1 to 368.0 while holding answer quality within its sweep
range (F1 51.8--53.3), and larger top-\(k\) or longer context budgets add
retrieval cost without a meaningful quality gain.
We compared policies trained with and without the action-cost penalty. The regularized policy
uses fewer actions, graph queries, and writes per trajectory, with mean
reductions of 0.058, 0.057, and 0.025, respectively (paired 95\% CIs:
[0.013, 0.108], [0.025, 0.097], and [0.012, 0.040]). The estimated F1 difference
is \(-0.07\) points (95\% CI [\(-2.26\), 2.14]).
Source support decreases by 3.33 points (95\% CI for the decrease:
[0.33, 6.33]). We therefore interpret action-cost regularization as a
modest efficiency control rather than a source of answer-quality gains.
In the primary evaluation, GraphWrite-RL invokes graph actions in 34.00\%
of held-out trajectories, indicating selective rather than indiscriminate
use of the graph interface.

\FloatBarrier

\section{Conclusion}

GraphWrite-RL learns which source-derived relations to write to an episode graph
and how to reuse them to retrieve further evidence. The Evidence Ledger
restricts final answer citations to original passages read by the agent.
On the three multi-hop benchmarks, the primary Qwen 7B policy outperforms
all evaluated baselines. On single-hop PopQA, Search-R1 leads by 5.80 EM and 1.58 F1.
The matched ablations distinguish the contribution of informative candidates
and validation feedback from the further gain of retaining accepted relations
for later retrieval. The latter gain persists with the auxiliary graph bonus
disabled. In paired replays, keeping a written edge available at the graph query
affected whether the policy went on to search for another source passage. Blinded semantic evaluation
finds that rewarding source support improves support from the cited passages,
and the stress tests verify the Ledger's provenance checks in the tested cases.
We evaluated GraphWrite-RL on question answering with 3B and 7B Qwen policies.
Future work could extend the approach to other tasks and strengthen checks
on whether the cited passages jointly support an answer.

\bibliography{aaai2027}

\onecolumn
\appendix
\section*{Technical Supplement}
\makeatletter
\newcommand{\supplementcite}[1]{\begingroup\@fileswfalse#1\endgroup}
\makeatother
\raggedbottom
\setcounter{table}{0}
\renewcommand{\thetable}{S\arabic{table}}

The supplement documents the action and reward checks, training and evaluation
settings, and additional analyses for the GraphWrite-RL policy and ablations.

\section*{Appendix A. Verification and Reward}

\subsection{Action Observations and Deterministic Verifiers}

The five actions in Figure~\ref{fig:method-sarl} correspond to the following tool calls.

\begin{center}
\centering
\small
\setlength{\tabcolsep}{3pt}
\begin{tabular}{@{}>{\raggedright\arraybackslash}p{0.16\textwidth}
                    >{\raggedright\arraybackslash}p{0.52\textwidth}@{}}
\toprule
Paper action & Runtime action \\
\midrule
\textsc{search} & \texttt{retrieve\_source} \\
\textsc{read} & \texttt{read\_source} \\
\textsc{write} & \texttt{commit\_edge(candidate\_id)} \\
\textsc{use} & \texttt{retrieve\_node}, \texttt{retrieve\_edge},
                \texttt{expand\_subgraph} \\
\textsc{answer} & \texttt{answer} \\
\bottomrule
\end{tabular}
\end{center}

\textbf{Candidate selection.}
A search returns passage identifiers, titles, and snippets. It may also
show the number and names of distinct relation types. Reading a passage
adds its text to the Evidence Ledger and reveals eligible candidates.
The environment filters candidates by query relevance and source support
and excludes duplicates and self-loops. For a write, the policy selects a candidate by identifier.
The environment checks the cited Ledger entry again before adding the edge to the graph.

\textbf{Lexical support.}
The verifier lowercases text, replaces each run of characters outside
the ranges \texttt{a-z} and \texttt{0-9} with one space, and trims whitespace.
It matches answers and edge endpoints as whole phrases.
An answer needs at least one cited passage whose body contains the
nonempty normalized answer. Every citation must refer to a passage
read before the answer. For an edge, the verifier searches the passage
title and body together for both endpoints. It rejects empty objects
and placeholders such as \emph{unknown}.

\textbf{Relation cues.}
For the 11 relations in the candidate bank, the verifier accepts either
the relation name as a whole phrase or any cue below as a substring
of the normalized source text.

\begin{center}
\small
\setlength{\tabcolsep}{5pt}
\begin{tabular}{@{}ll@{}}
\toprule
Relation & Cues \\
\midrule
Award received & award, received, winner, won \\
Cause of death & cause of death, died of, died from, death \\
Composer & composer, composed, music was composed, music by, score by \\
Date of birth & born, date of birth, birthday \\
Date of death & died, date of death, death \\
Director & directed, director, written and directed \\
Father & father, son of, daughter of, parents were, second son \\
Mother & mother, son of, daughter of, parents were, by his wife, by her husband \\
Place of birth & born in, birthplace, place of birth \\
Place of death & died in, place of death \\
Spouse & spouse, wife, husband, married, consort \\
\bottomrule
\end{tabular}
\end{center}

For \emph{place of birth}, the runtime verifier also matches the words
\emph{born} and \emph{in}, in that order, with at most 80 intervening
characters. The primary policy's Stage A demonstrations used the earlier
rule without this additional pattern. The released code specifies the
full checks in \path{src/cograph_r1/eval/v32_source_verifier.py}
and the demonstration settings in \path{configs/stage_a_primary.patch}.

\subsection{Graph Credit and Terminal Reward}

For graph credit, at least one endpoint of a supported edge must occur
as a whole phrase in the question or reference answer. The policy has no access
to the reference answer during rollout.

For diagnostics, we track progress through the retrieval loop with a
potential function \supplementcite{\citep{ng1999shaping}}. In our setting,
\(\Phi=0.5I_1+0.2I_2+0.3I_3\).
The full policy earns graph credit only if it completes the loop with a
validated read and passes the terminal checks. Context compaction or
response truncation also prevents a positive reward.

\subsection{Deterministic Admissibility Suite}

We selected two held-out questions per dataset. For each question we
scripted one clean trajectory and six traps, keeping the reference
answer fixed while varying the evidence available to the verifier. Table~\ref{tab:s-e4-expanded} describes the
paired tests behind Table~\ref{tab:e4-stress}.

\begin{table}[!htbp]
\centering
\small
\setlength{\tabcolsep}{5pt}
\begin{tabular}{@{}>{\raggedright\arraybackslash}p{0.20\textwidth}
                   >{\raggedright\arraybackslash}p{0.74\textwidth}@{}}
\toprule
Test & Specification \\
\midrule
Inputs & Two questions each from 2WikiMultiHopQA, HotpotQA, and MuSiQue, with supporting passages and distractors. \\
Traps & Fabricated passage ID, read after answering, citation of a generated edge, unsupported relation, irrelevant citation, or citation of an unread passage. \\
Comparison & We scored each of the 42 cases twice with the training reward function, enabling the Ledger checks in one run and disabling them in the other. \\
Ledger enabled & All six clean controls earned positive reward. All 36 traps received a nonpositive reward. \\
Ledger disabled & All 36 traps earned positive reward. \\
Reproduction & \path{scripts/run_ledger_cases.py} constructs and scores the cases. \path{scripts/check_ledger.py} checks the archived outcomes. \\
\bottomrule
\end{tabular}
\caption{Deterministic tests of answer evidence. The six controls and 36 traps use scripted actions.}
\label{tab:s-e4-expanded}
\end{table}

\FloatBarrier

\section*{Appendix B. Training and Evaluation}

\subsection{Datasets, Evaluation Split, and Baselines}

\textbf{Evaluation samples.}
We held out 200 questions each from 2WikiMultiHopQA
\supplementcite{\citep{ho2020constructing}}, HotpotQA
\supplementcite{\citep{yang2018hotpotqa}}, and MuSiQue
\supplementcite{\citep{trivedi2022musique}}. The 600 questions were reserved
for evaluation. Table~\ref{tab:main-answer-results} reports results on
1,000 single-hop PopQA questions \supplementcite{\citep{mallen2023trust}}
in separate columns. The in-domain average excludes PopQA, which we also
excluded from training, tuning, and checkpoint selection.

\textbf{Passages and candidates.}
The source pools contain 6,119 passages for 2Wiki, 9,811 for HotpotQA,
and 11,656 for MuSiQue. For HotpotQA, we built the pool from aligned
\texttt{context} and \texttt{supporting\_facts} entries in the HippoRAG
release. Retrieval searches the full pool for each question.
We used Qwen-Max to extract 10,746 candidate records from the three
corpora, covering 17,069 distinct entity strings and 11 relation types.
The bank is fixed. A policy gains access to candidate details by
reading the associated passage.

\textbf{Retrieval and baselines.}
GraphWrite-RL and its ablations combine lexical and title matches
and retrieve up to five passages per search. NaiveRAG uses the same
retriever without graph expansion. StandardRAG expands queries with
terms from the candidate bank. Our implementations of LightRAG, PathRAG,
and HyperGraphRAG use this bank to construct context for a shared
answer generator. NaiveGeneration answers directly. KGEIR uses its
original prompts for relation extraction, gap analysis, and reasoning
with the same text retriever and Qwen2.5-7B-Instruct backbone as GraphWrite-RL.
We scored all 600 questions, assigning zero to the 63 KGEIR pipeline failures.
GraphRAG-R1 uses HippoRAG and Search-R1 uses dense E5 retrieval
(top \(k=3\)). The comparison in Table~\ref{tab:main-answer-results}
therefore measures the performance of each system as a whole.

\subsection{Training Configuration of Learned Baselines}

GraphRAG-R1 and Search-R1 use Qwen2.5-7B-Instruct and the same fixed
2,400-question training/development pool. We retain each method's native
objective and action interface under fixed training settings. The 600-example
held-out split is used only after checkpoint selection.
Table~\ref{tab:learned-baseline-training} records the resulting configurations.

\begin{table}[!htbp]
\centering
\small
\setlength{\tabcolsep}{4pt}
\begin{tabular}{@{}>{\raggedright\arraybackslash}p{0.16\textwidth}
                    >{\raggedright\arraybackslash}p{0.39\textwidth}
                    >{\raggedright\arraybackslash}p{0.39\textwidth}@{}}
\toprule
Item & GraphRAG-R1 & Search-R1 \\
\midrule
Data
& 2,400 training questions (800 per in-domain dataset); the separate 600-question split is held out
& 2,160 optimization and 240 development questions drawn from the same 2,400-question pool; the same 600 questions are held out \\
Objective and interface
& Three stages: format SFT, PRA-constrained GRPO, and CAF-constrained GRPO, with the native graph--text retrieval interface
& Outcome-only answer-EM GRPO with the native search--answer interface and retrieved-token loss masking \\
Optimization
& LoRA \(r=64,\alpha=128\), dropout 0.05 from the exported adapter metadata; learning rate \(5\times10^{-6}\), sampling temperature 1.0, and at most 8 retrievals
& Learning rate \(1\times10^{-6}\), warmup ratio 0.285, actor KL-loss coefficient 0.001, batch size 8, two rollouts per prompt, sampling temperature 1.0, and at most 2 search turns \\
Training length
& One SFT epoch followed by the two native GRPO stages
& One-epoch cap of 171 GRPO updates, with checkpoints retained at steps 100, 150, and 170 \\
Seed record
& One fixed retraining run; the recorded global training seed is 42
& One fixed retraining run; the recorded global training seed is 42 \\
Checkpoint rule
& Final checkpoint after the three-stage schedule; no held-out result is used for selection
& Best development EM/F1 among steps 100, 150, and 170; step 100 is selected before the held-out evaluation \\
\bottomrule
\end{tabular}
\caption{Training and checkpoint-selection configurations for the two learned
baselines in Table~1 of the main paper.}
\label{tab:learned-baseline-training}
\end{table}

\subsection{Answer-Quality Metric Details}

We compute exact match and token-level F1 using SQuAD-style normalization.
Both metrics are reported on a 0--100 scale.

For the SBERT diagnostic, we encode the normalized prediction and
each reference with \texttt{all-MiniLM-L6-v2}
\supplementcite{\citep{reimers2019sentencebert}}. The embedding scorer
treats punctuation as word boundaries and maps Boolean answers to
\emph{yes} or \emph{no}. We take the highest cosine similarity over
references, assign zero to an empty prediction, and multiply the mean
by 100. SBERT is a post hoc measure of answer similarity.

\subsection{Training Configuration}

\textbf{Initialization.}
We used 4,176 training questions from 2Wiki to construct 102,962 action
records for learning the tool format. None of these questions matched
the 800 training or 200 held-out 2Wiki questions after normalization.
The final refinement used 399 action targets from 57 questions across
domains. The controlled comparisons share this initializer.

\textbf{Stage A demonstrations.}
We constructed the targets from gold answers and supporting passages
for 2,400 training questions. Both training sets include 12,000 actions
from source-only trajectories and 14,400 from recovery trajectories.
They differ in the number of questions with an eligible bridge relation.
Each such question contributes seven graph-navigation actions.

\begin{center}
\small
\setlength{\tabcolsep}{7pt}
\begin{tabular}{@{}lrrr@{}}
\toprule
Training set & Eligible questions & Graph-navigation actions & Total actions \\
\midrule
Primary policy (Table~\ref{tab:main-answer-results}) & 158 & 1,106 & 27,506 \\
Matched ablations (Table~\ref{tab:e2-ablation}) & 165 & 1,155 & 27,555 \\
\bottomrule
\end{tabular}
\end{center}

Table~\ref{tab:training-config} gives the settings for the primary policy.
The matched full policy and the three runs in Table~\ref{tab:s-three-seed}
used the same 27,555 targets as the ablations.

\begin{table}[!htbp]
\centering
\small
\setlength{\tabcolsep}{4pt}
\begin{tabular}{>{\raggedright\arraybackslash}p{0.18\textwidth}>{\raggedright\arraybackslash}p{0.25\textwidth}>{\raggedright\arraybackslash}p{0.25\textwidth}>{\raggedright\arraybackslash}p{0.25\textwidth}}
\toprule
Item & Stage A & Stage B & Stage C \\
\midrule
Objective & Supervised action prediction & GRPO with a larger graph bonus & GRPO with a smaller graph bonus \\
Initialization & Shared action-format initializer & Stage A adapter checkpoint & Stage B checkpoint and its LoRA adapter \\
LoRA & \(r=64,\alpha=128\), dropout 0.05. Targets q/k/v/o/gate/up/down projections & \(r=64,\alpha=128\), default veRL dropout. Targets linear-qkv/proj/fc1/fc2 & Same as Stage B \\
Learning rate & \(1\times10^{-5}\) & \(5\times10^{-6}\) & \(5\times10^{-6}\) \\
Batching & Microbatch of 2, 8 accumulation steps, effective batch of 16 & 4 prompts per step, 4 rollouts per prompt, PPO minibatch of 4, microbatch of 1 per GPU & Same as Stage B \\
Training length & 1 epoch over 27,506 actions (1,720 optimizer steps) & 200 GRPO updates & 600 GRPO updates \\
Limits & Sequence length 4,096 & 12 actions, up to 5 source results and 10 graph results per call, 160 new tokens per step, 5 answer citations, 2 candidate source links & Same action limits. Maximum response and model lengths of 8,192 and 12,288 tokens \\
Reward & Supervised targets & \(\lambda_{\mathrm{graph}}=0.30\), \(\epsilon=0.05\), \(\alpha_{\mathrm{cost}}=0.05\), \(\beta_{\mathrm{viol}}=0.20\) & Same as Stage B except \(\lambda_{\mathrm{graph}}=0.10\) \\
GRPO & -- & Actor KL loss coefficient 0.001. No critic, learned reward model, or KL term in the reward & Same as Stage B \\
Hardware & 1 GPU & 4 GPUs & 4 GPUs \\
\midrule
Runtime & \multicolumn{3}{>{\raggedright\arraybackslash}p{0.74\textwidth}}{The primary run used NVIDIA H800 GPUs with Python 3.12.3, PyTorch 2.7.0+cu128, Transformers 4.51.1, PEFT 0.19.1, vLLM 0.9.1, and veRL 0.9.0.dev. The matched ablations and training-seed study used NVIDIA H20 GPUs.} \\
Seeds & \multicolumn{3}{>{\raggedright\arraybackslash}p{0.74\textwidth}}{The primary run and the matched ablations used seed 42. The separate stability study used seeds 42, 43, and 44. We fixed the primary model before that study.} \\
\bottomrule
\end{tabular}
\caption{Training settings for the primary 7B GraphWrite-RL policy in Table~\ref{tab:main-answer-results}. Both GRPO stages enforce the same evidence checks and require a completed retrieval loop for graph credit.}
\label{tab:training-config}
\end{table}

\FloatBarrier

\subsection{Code and Reproduction}

The repository at \url{https://github.com/GuoliangXu/GraphWrite-RL}
includes training and evaluation scripts, data preparation instructions,
and both Stage A datasets. Its README links to the 7B checkpoint and
explains how to load the matching LoRA adapter.

\FloatBarrier

\section*{Appendix C. Additional Results}

\subsection{How We Measured Source Support}

\begin{table}[!htbp]
\centering
\small
\setlength{\tabcolsep}{4pt}
\begin{tabular}{@{}p{0.20\textwidth}p{0.10\textwidth}rrp{0.34\textwidth}@{}}
\toprule
Method & Split & \(Q_{\mathrm{src}}\) & Support & Support semantics \\
\midrule
\multicolumn{5}{l}{\emph{Evidence-Ledger diagnostics}} \\
GraphWrite-RL (Table~1) & ID avg. & 44.23 & 67.00 & pre-answer Evidence-Ledger source \\
GraphWrite-RL (Table~1) & PopQA & 47.73 & 90.30 & pre-answer Evidence-Ledger source \\
\midrule
\multicolumn{5}{l}{\emph{Static retrieved-context diagnostics}} \\
NaiveRAG & PopQA & 48.08 & 93.10 & retrieved-context substring \\
StandardRAG & PopQA & 49.24 & 93.30 & retrieved-context substring \\
LightRAG & PopQA & 46.67 & 94.30 & retrieved-context substring \\
PathRAG & PopQA & 47.52 & 94.00 & retrieved-context substring \\
HyperGraphRAG & PopQA & 37.24 & 81.70 & retrieved-context substring \\
\midrule
\multicolumn{5}{l}{\emph{Trained RL baselines without Evidence-Ledger fields}} \\
GraphRAG-R1 & PopQA & -- & -- & no ledger fields \\
Search-R1 & PopQA & -- & -- & no ledger fields \\
\bottomrule
\end{tabular}
\caption{GraphWrite-RL checks the answer against cited passages read before
answering. The static methods check for the answer in the retrieved context.
The two support rates cannot be compared directly.}

\label{tab:s-source-diagnostics}
\end{table}

\subsection{Matched Mechanism Study}

Table~\ref{tab:s-arm-crosswalk} maps the variant names to the identifiers
in the released results. All comparisons use the same 600 held-out
questions. The full policy in Table~\ref{tab:e2-ablation} scored 53.29 F1.
The primary policy in Table~\ref{tab:main-answer-results} scored 54.13 F1
in a separate run.

\begin{table}[!htbp]
\centering
\small
\setlength{\tabcolsep}{4pt}
\begin{tabular}{@{}>{\raggedright\arraybackslash}p{0.09\textwidth}
                    >{\raggedright\arraybackslash}p{0.28\textwidth}
                    >{\raggedright\arraybackslash}p{0.58\textwidth}@{}}
\toprule
ID & Variant & Controlled condition \\
\midrule
Full & GraphWrite-RL & queryable episode writes, source-admissible answer credit, and \(B_{\mathrm{graph}}\) \\
T0 & Text only & no graph interface \\
P0 & Masked edge candidates & graph actions with hidden candidate content and no queryable writes \\
W0 & Write feedback, but no queryable writes & full candidates and validation, with accepted writes kept outside the graph \\
D4 & Queryable writes, no auxiliary graph credit & complete \textsc{write}/\textsc{use} interface with \(B_{\mathrm{graph}}=0\) \\
D1 & F1-only reward & F1 replaces \(Q_{\mathrm{src}}\) without a lexical support requirement. Graph credit, action cost, and violation penalties remain. \\
D0-FullEnv & SFT only (no GRPO) & Stage-A policy evaluated with the complete inference interface \\
D6 & No action-cost term & complete method with only \(\alpha_{\mathrm{cost}}=0\) \\
D3 & Legacy no-intervention diagnostic & episode writes and graph queries disabled \\
\bottomrule
\end{tabular}
\caption{Policy variants and their identifiers in the released results.
In W0, the policy sees whether a write succeeded but cannot retrieve
the accepted relation from the graph.}

\label{tab:s-arm-crosswalk}
\end{table}

\clearpage
Table~\ref{tab:s-mechanism-by-dataset} breaks down the seven trained
conditions in Table~\ref{tab:e2-ablation} by dataset. P0 preserves the
action format while masking candidate content. Its source support is
lower than that of the text-only policy, so the gain from P0 to W0
may partly reflect a recovery in citation quality.

W0 and D4 expose the same candidates and give the same feedback on
successful writes. Both omit the auxiliary graph bonus. In D4, the policy
can query accepted relations and use them to guide later searches.
The D4 minus W0 comparison measures the benefit of this reuse.

\begin{table}[!htbp]
\centering
\small
\setlength{\tabcolsep}{3.3pt}
\begin{tabular}{@{}llrrrrr@{}}
\toprule
Variant & Scope & EM & F1 & \(Q_{\mathrm{src}}\) & Support & Violation \\
\midrule
GraphWrite-RL & Overall & 45.33 & 53.29 & 44.06 & 65.50 & 0.50 \\
 & 2Wiki & 65.50 & 69.66 & 62.06 & 78.00 & 0.50 \\
 & HotpotQA & 42.00 & 52.39 & 44.93 & 72.00 & 1.00 \\
 & MuSiQue & 28.50 & 37.83 & 25.19 & 46.50 & 0.00 \\
\midrule
Text only & Overall & 26.17 & 34.57 & 24.10 & 65.83 & 0.00 \\
 & 2Wiki & 40.00 & 45.37 & 34.08 & 75.50 & 0.00 \\
 & HotpotQA & 23.00 & 34.25 & 25.18 & 62.50 & 0.00 \\
 & MuSiQue & 15.50 & 24.11 & 13.03 & 59.50 & 0.00 \\
\midrule
Masked edge candidates & Overall & 24.17 & 33.72 & 20.80 & 48.00 & 3.17 \\
 & 2Wiki & 34.50 & 39.70 & 28.06 & 64.00 & 3.50 \\
 & HotpotQA & 22.00 & 33.58 & 22.17 & 50.50 & 5.00 \\
 & MuSiQue & 16.00 & 27.88 & 12.16 & 29.50 & 1.00 \\
\midrule
Write feedback, no queryable writes & Overall & 36.17 & 44.52 & 33.56 & 61.33 & 0.33 \\
 & 2Wiki & 47.00 & 51.90 & 36.41 & 62.00 & 0.00 \\
 & HotpotQA & 37.50 & 48.36 & 40.51 & 70.50 & 1.00 \\
 & MuSiQue & 24.00 & 33.29 & 23.76 & 51.50 & 0.00 \\
\midrule
Queryable writes, no auxiliary graph credit & Overall & 46.00 & 54.94 & 46.72 & 70.33 & 0.00 \\
 & 2Wiki & 63.50 & 70.00 & 61.49 & 79.00 & 0.00 \\
 & HotpotQA & 42.00 & 53.33 & 46.49 & 71.00 & 0.00 \\
 & MuSiQue & 32.50 & 41.50 & 32.17 & 61.00 & 0.00 \\
\midrule
F1-only reward & Overall & 43.50 & 51.80 & 32.63 & 49.17 & 0.50 \\
 & 2Wiki & 61.00 & 66.76 & 40.76 & 53.00 & 0.00 \\
 & HotpotQA & 37.50 & 48.85 & 37.90 & 61.00 & 0.00 \\
 & MuSiQue & 32.00 & 39.80 & 19.23 & 33.50 & 1.50 \\
\midrule
SFT only (no GRPO) & Overall & 40.17 & 48.51 & 34.39 & 53.83 & 8.83 \\
 & 2Wiki & 56.50 & 62.75 & 50.10 & 67.50 & 5.00 \\
 & HotpotQA & 38.50 & 47.99 & 37.25 & 59.00 & 11.50 \\
 & MuSiQue & 25.50 & 34.78 & 15.81 & 35.00 & 10.00 \\
\bottomrule
\end{tabular}
\caption{Overall and per-dataset results for the seven training conditions in Table~\ref{tab:e2-ablation}. All metrics use a 0--100 scale.}
\label{tab:s-mechanism-by-dataset}
\end{table}

\subsubsection{Use of the Action Budget}
Each policy had the same limit of 12 actions. Table~\ref{tab:s-mechanism-behavior}
shows how the policies allocated those actions across searches, reads,
writes, and graph queries on the 600 held-out questions.

\begin{table}[!htbp]
\centering
\small
\setlength{\tabcolsep}{4.2pt}
\begin{tabular}{@{}lrrrrrr@{}}
\toprule
Variant & Text calls & Graph calls & Writes & Reads & Source tokens & Response tokens \\
\midrule
Text only & 1.00 & 0.00 & 0.00 & 1.00 & 251.4 & 785.0 \\
Masked edge candidates & 1.08 & 0.23 & 0.23 & 1.07 & 248.9 & 1182.9 \\
Write feedback, no queryable writes & 1.69 & 0.34 & 0.34 & 1.69 & 401.6 & 1801.3 \\
Queryable writes, no auxiliary graph credit & 2.03 & 0.35 & 0.35 & 1.94 & 482.2 & 2056.5 \\
GraphWrite-RL & 2.03 & 0.34 & 0.33 & 2.00 & 482.8 & 2055.0 \\
\bottomrule
\end{tabular}
\caption{Mean action and token counts per trajectory. Text calls count
searches, and reads count passages opened. P0 simulates writes. W0 reports
whether a write succeeded but keeps the edge out of the graph. In D4 and
GraphWrite-RL, the policy can retrieve the edges it writes.}
\label{tab:s-mechanism-behavior}
\end{table}

\clearpage
In both Stage B controls (P0 and W0), every trajectory with a successful
write included a later graph query (Table~\ref{tab:s-control-behavior-gates}).

\begin{table}[!htbp]
\centering
\small
\setlength{\tabcolsep}{3.2pt}
\begin{tabular}{@{}lrrrrrr@{}}
\toprule
Variant & \(n\) & Share & Graph query & Source read & Empty loop & Truncated \\
\midrule
Masked edge candidates & 1122 & 35.06\% & 100.00\% & 97.59\% & 0.53\% & 1.43\% \\
Write feedback, no queryable writes & 1102 & 34.44\% & 100.00\% & 98.91\% & 0.09\% & 0.27\% \\
\bottomrule
\end{tabular}
\caption{Of the 3,200 training trajectories per control, \(n\) had a
successful write. The last four columns show what happened after the write
in those trajectories. An empty loop means that repeated graph queries
returned no edges.}
\label{tab:s-control-behavior-gates}
\end{table}

Tables~\ref{tab:s-mechanism-answer-ci} and
\ref{tab:s-mechanism-source-ci} report the paired overall contrasts. Deltas are
left condition minus right condition, in percentage points. Intervals use
20,000 paired bootstrap resamples of the same 600 questions, with
bootstrap seed 20260717.

\begin{table}[!htbp]
\centering
\small
\setlength{\tabcolsep}{5pt}
\begin{tabular}{@{}lcc@{}}
\toprule
Comparison & \(\Delta\)EM [95\% CI] & \(\Delta\)F1 [95\% CI] \\
\midrule
GraphWrite-RL -- Text only & +19.17 [15.50, 23.00] & +18.72 [15.11, 22.48] \\
Masked candidates -- Text only & -2.00 [-5.50, 1.50] & -0.86 [-4.48, 2.79] \\
Write feedback -- Masked candidates & +12.00 [8.33, 15.83] & +10.80 [7.01, 14.56] \\
Queryable writes -- Write feedback & +9.83 [6.67, 13.00] & +10.43 [7.33, 13.56] \\
GraphWrite-RL -- Queryable writes, no auxiliary graph credit & -0.67 [-3.50, 2.17] & -1.65 [-4.31, 0.90] \\
GraphWrite-RL -- F1-only reward & +1.83 [-1.33, 5.00] & +1.49 [-1.43, 4.43] \\
GraphWrite-RL -- SFT only & +5.17 [2.00, 8.17] & +4.79 [1.76, 7.80] \\
\bottomrule
\end{tabular}
\caption{Paired answer-quality contrasts for the matched mechanism study.}
\label{tab:s-mechanism-answer-ci}
\end{table}

\begin{table}[!htbp]
\centering
\small
\setlength{\tabcolsep}{5pt}
\begin{tabular}{@{}lcc@{}}
\toprule
Comparison & \(\Delta Q_{\mathrm{src}}\) [95\% CI] & \(\Delta\)Support [95\% CI] \\
\midrule
GraphWrite-RL -- Text only & +19.96 [16.35, 23.65] & -0.33 [-4.67, 4.00] \\
Masked candidates -- Text only & -3.30 [-6.69, 0.06] & -17.83 [-22.33, -13.33] \\
Write feedback -- Masked candidates & +12.76 [9.00, 16.49] & +13.33 [8.83, 17.67] \\
Queryable writes -- Write feedback & +13.16 [9.87, 16.51] & +9.00 [5.17, 12.83] \\
GraphWrite-RL -- Queryable writes, no auxiliary graph credit & -2.66 [-5.32, -0.06] & -4.83 [-8.17, -1.50] \\
GraphWrite-RL -- F1-only reward & +11.43 [8.10, 14.85] & +16.33 [12.17, 20.50] \\
GraphWrite-RL -- SFT only & +9.67 [6.70, 12.71] & +11.67 [8.00, 15.33] \\
\bottomrule
\end{tabular}
\caption{Paired source-diagnostic contrasts for the matched mechanism study.
These quantities share the Evidence-Ledger semantics within this study.}
\label{tab:s-mechanism-source-ci}
\end{table}

\FloatBarrier

Tables~\ref{tab:s-mechanism-dataset-answer-ci} and
\ref{tab:s-mechanism-dataset-source-ci} report paired differences by dataset.
On MuSiQue, making writes queryable increased F1 and lexical support.
For the auxiliary graph bonus, the F1 interval includes zero.

\begin{table}[!htbp]
\centering
\small
\setlength{\tabcolsep}{4pt}
\begin{tabular}{@{}llcc@{}}
\toprule
Comparison & Dataset & \(\Delta\)EM [95\% CI] & \(\Delta\)F1 [95\% CI] \\
\midrule
Full -- Text & 2Wiki & +25.50 [19.00, 32.00] & +24.29 [18.14, 30.60] \\
 & HotpotQA & +19.00 [12.00, 26.00] & +18.15 [11.31, 24.95] \\
 & MuSiQue & +13.00 [7.00, 19.00] & +13.72 [7.88, 19.70] \\
\midrule
Masked -- Text & 2Wiki & -5.50 [-12.50, 1.50] & -5.67 [-12.57, 1.14] \\
 & HotpotQA & -1.00 [-6.50, 4.50] & -0.66 [-6.86, 5.67] \\
 & MuSiQue & +0.50 [-4.50, 6.00] & +3.77 [-1.90, 9.48] \\
\midrule
Feedback -- Masked & 2Wiki & +12.50 [5.00, 20.00] & +12.20 [4.91, 19.53] \\
 & HotpotQA & +15.50 [9.50, 22.00] & +14.78 [8.70, 21.09] \\
 & MuSiQue & +8.00 [2.00, 14.00] & +5.41 [-0.68, 11.43] \\
\midrule
Queryable -- Feedback & 2Wiki & +16.50 [10.50, 22.50] & +18.10 [12.09, 24.29] \\
 & HotpotQA & +4.50 [-0.50, 9.50] & +4.97 [0.40, 9.65] \\
 & MuSiQue & +8.50 [3.50, 14.00] & +8.21 [3.00, 13.56] \\
\midrule
Full -- No bonus & 2Wiki & +2.00 [-2.50, 6.50] & -0.33 [-4.40, 3.77] \\
 & HotpotQA & +0.00 [-5.00, 5.00] & -0.94 [-5.38, 3.46] \\
 & MuSiQue & -4.00 [-9.50, 1.50] & -3.67 [-8.68, 1.35] \\
\midrule
Full -- F1-only & 2Wiki & +4.50 [-0.50, 9.50] & +2.91 [-1.79, 7.74] \\
 & HotpotQA & +4.50 [-0.50, 10.00] & +3.55 [-1.65, 8.88] \\
 & MuSiQue & -3.50 [-9.50, 2.50] & -1.97 [-7.24, 3.27] \\
\midrule
Full -- SFT & 2Wiki & +9.00 [4.00, 14.00] & +6.91 [2.48, 11.54] \\
 & HotpotQA & +3.50 [-2.00, 9.00] & +4.40 [-1.06, 10.07] \\
 & MuSiQue & +3.00 [-2.50, 9.00] & +3.05 [-2.33, 8.63] \\
\bottomrule
\end{tabular}
\caption{Per-dataset paired answer-quality contrasts for the matched mechanism
study.}
\label{tab:s-mechanism-dataset-answer-ci}
\end{table}

\begin{table}[!htbp]
\centering
\small
\setlength{\tabcolsep}{4pt}
\begin{tabular}{@{}llcc@{}}
\toprule
Comparison & Dataset & \(\Delta Q_{\mathrm{src}}\) [95\% CI] &
\(\Delta\)Support [95\% CI] \\
\midrule
Full -- Text & 2Wiki & +27.98 [21.79, 34.32] & +2.50 [-3.50, 8.50] \\
 & HotpotQA & +19.75 [13.00, 26.46] & +9.50 [3.00, 16.00] \\
 & MuSiQue & +12.16 [6.25, 18.18] & -13.00 [-22.00, -4.00] \\
\midrule
Masked -- Text & 2Wiki & -6.02 [-12.68, 0.49] & -11.50 [-18.00, -5.00] \\
 & HotpotQA & -3.01 [-9.06, 3.02] & -12.00 [-20.50, -4.00] \\
 & MuSiQue & -0.87 [-5.66, 3.90] & -30.00 [-38.00, -22.00] \\
\midrule
Feedback -- Masked & 2Wiki & +8.35 [1.15, 15.52] & -2.00 [-9.00, 5.00] \\
 & HotpotQA & +18.34 [11.72, 24.99] & +20.00 [12.00, 28.00] \\
 & MuSiQue & +11.60 [6.25, 17.13] & +22.00 [14.00, 30.00] \\
\midrule
Queryable -- Feedback & 2Wiki & +25.08 [18.46, 31.77] & +17.00 [11.00, 23.50] \\
 & HotpotQA & +5.98 [1.09, 10.93] & +0.50 [-5.50, 6.00] \\
 & MuSiQue & +8.41 [3.35, 13.61] & +9.50 [2.00, 17.00] \\
\midrule
Full -- No bonus & 2Wiki & +0.57 [-3.27, 4.45] & -1.00 [-5.00, 3.00] \\
 & HotpotQA & -1.56 [-6.12, 2.92] & +1.00 [-4.50, 6.50] \\
 & MuSiQue & -6.98 [-12.25, -1.69] & -14.50 [-22.00, -7.00] \\
\midrule
Full -- F1-only & 2Wiki & +21.31 [14.71, 27.81] & +25.00 [18.00, 32.00] \\
 & HotpotQA & +7.02 [1.61, 12.51] & +11.00 [4.00, 18.00] \\
 & MuSiQue & +5.96 [0.90, 11.20] & +13.00 [6.00, 20.00] \\
\midrule
Full -- SFT & 2Wiki & +11.97 [7.29, 16.87] & +10.50 [5.50, 15.50] \\
 & HotpotQA & +7.68 [2.20, 13.31] & +13.00 [7.00, 19.50] \\
 & MuSiQue & +9.38 [4.05, 14.82] & +11.50 [4.00, 19.00] \\
\bottomrule
\end{tabular}
\caption{Per-dataset paired source-diagnostic contrasts for the matched
mechanism study.}
\label{tab:s-mechanism-dataset-source-ci}
\end{table}

\FloatBarrier

\subsection{Fixed-Action Replay Diagnostic}

We replayed the primary policy's actions and final answer while either
hiding written edges or rejecting writes (Table~\ref{tab:s-e3-replay}).
Holding the actions fixed lets us check whether they remain valid.
EM and F1 cannot change in this test. In Tables~\ref{tab:s-prefix-replay-absolute}
to~\ref{tab:s-prefix-replay-behavior}, we let the policy choose new actions
after the graph query.

\begin{table}[!htbp]
\centering
\small
\setlength{\tabcolsep}{3.0pt}
\begin{tabular}{lrrrrrrr}
\toprule
Replay & EM & F1 & \(Q_{\mathrm{src}}\) & Supp. & Invalid & Viol. & Tok. \\
\midrule
Anchor & 45.33 & 54.13 & 44.23 & 67.00 & 0.00 & 0.33 & 478.93 \\
Edge mask & 45.33 & 54.13 & 44.07 & 66.67 & 0.67 & 1.00 & 471.93 \\
Write off & 45.33 & 54.13 & 44.07 & 66.67 & 34.00 & 34.33 & 470.95 \\
\bottomrule
\end{tabular}
\caption{Fixed-action replay on the 600 held-out questions. The anchor
is the original trajectory for each question.}

\label{tab:s-e3-replay}
\end{table}

\subsection{Blinded Semantic-Support Evaluation}

We asked \texttt{gpt-5.4-2026-03-05} \supplementcite{\citep{openai2026gpt54}}
to assess answers from the matched full policy and the F1-only policy on
the same 600 questions. The judge saw only the question, the answer, and
the cited passages read before answering. We excluded six invalid citations
and kept all 1,200 answers, including one left without a valid citation.

An answer was \emph{fully supported} if the passages stated or clearly
implied every material claim, and \emph{partially supported} if they
supported only some. The judge marked answers with no supporting evidence
as \emph{unsupported} and reserved \emph{unjudgeable} for unusable inputs
or answers with no interpretable factual claim. Only fully supported
answers counted as positive.

We fixed the rubric before scoring, set reasoning effort to low, and used
the judgments only for evaluation. We estimated confidence intervals from
20,000 paired bootstrap resamples of the questions (seed 20260719).

\begin{table}[!htbp]
\centering
\small
\setlength{\tabcolsep}{5pt}
\begin{tabular}{@{}lrrc@{}}
\toprule
Dataset & GraphWrite-RL & F1-only & \(\Delta\) [95\% CI] \\
\midrule
Overall & 35.83 & 23.17 & +12.67 [9.00, 16.33] \\
2Wiki & 44.00 & 17.50 & +26.50 [19.50, 33.50] \\
HotpotQA & 48.00 & 39.50 & +8.50 [2.00, 15.00] \\
MuSiQue & 15.50 & 12.50 & +3.00 [-1.50, 8.00] \\
\bottomrule
\end{tabular}
\caption{Percentage of answers fully supported by their cited passages.
Differences are GraphWrite-RL minus the F1-only policy, in percentage points.}
\label{tab:s-semantic-support}
\end{table}

The judge found full support for 215 of 600 answers from the matched
full policy and 139 of 600 from the F1-only policy
(Table~\ref{tab:s-semantic-support}). The paired interval excludes zero
for 2Wiki and HotpotQA and includes zero for MuSiQue.
The separate comparison with Search-R1 in the main paper used
the primary policy and all visible source text, including search snippets.

We checked the rubric against 96 human-labeled examples from
AttributionBench \supplementcite{\citep{li2024attributionbench}}.
We used 24 examples each from \mbox{AttributedQA}, ExpertQA, LFQA,
and Stanford-GenSearch. Without tuning on these examples, the judge
achieved a macro-F1 of 0.679 overall and 0.788 on \mbox{AttributedQA},
the subset closest to our short-answer task.

We also scored the 1,200 answers against their cited passages with
HHEM-2.1-Open \supplementcite{\citep{li2024hhem}}, limiting inputs to
512 tokens. On a 0--100 scale, mean consistency was 45.75 for GraphWrite-RL
and 39.20 for the F1-only policy, a difference of 6.55 points
(95\% CI [3.60, 9.49]). On the original 0--1 scale, 50.33\% of GraphWrite-RL
answers and 42.67\% of F1-only answers scored at least 0.5
(a difference of 7.67 percentage points, 95\% CI [3.50, 11.83]).

Against the GPT-5.4 labels, the lexical check achieved 92.09\% recall
and 47.38\% precision.

\clearpage

\subsection{Prefix-Fixed Branching Replay of Queryable Writes}

Table~\ref{tab:s-mechanism-by-dataset} compares policies trained with
and without queryable writes. Here we held the policy fixed and varied
whether it could retrieve an edge it had just written. We used the policy
trained without auxiliary graph credit. Before replay, we selected all 211
of its 600 trajectories in which it wrote a relation and later queried the
graph (142 from 2Wiki, 43 from HotpotQA, and 26 from MuSiQue).

\begin{table}[!htbp]
\centering
\small
\setlength{\tabcolsep}{2.8pt}
\begin{tabular}{@{}lrrrrrrrrr@{}}
\toprule
Dataset & \(n\) & \multicolumn{2}{c}{EM} & \multicolumn{2}{c}{F1} &
\multicolumn{2}{c}{\(Q_{\mathrm{src}}\)} & \multicolumn{2}{c}{Support} \\
\cmidrule(lr){3-4}\cmidrule(lr){5-6}\cmidrule(lr){7-8}\cmidrule(lr){9-10}
 & & Visible & Masked & Visible & Masked & Visible & Masked & Visible & Masked \\
\midrule
Overall & 211 & 58.77 & 26.54 & 67.93 & 31.24 & 59.56 & 14.43 & 78.67 & 27.96 \\
2Wiki & 142 & 67.61 & 33.10 & 73.65 & 35.51 & 65.58 & 16.75 & 81.69 & 30.99 \\
HotpotQA & 43 & 41.86 & 13.95 & 58.80 & 23.90 & 53.40 & 10.45 & 76.74 & 20.93 \\
MuSiQue & 26 & 38.46 & 11.54 & 51.77 & 20.06 & 36.87 & 8.31 & 65.38 & 23.08 \\
\bottomrule
\end{tabular}
\caption{Absolute outcomes for the prefix-fixed branching replay. Visible keeps
the written relation queryable; Masked removes only that relation. All outcome
values are percentages.}
\label{tab:s-prefix-replay-absolute}

\small
\setlength{\tabcolsep}{3.5pt}
\begin{tabular}{@{}lcccc@{}}
\toprule
Dataset & \(\Delta\)EM [95\% CI] & \(\Delta\)F1 [95\% CI] &
\(\Delta Q_{\mathrm{src}}\) [95\% CI] & \(\Delta\)Support [95\% CI] \\
\midrule
Overall & +32.23 [25.12, 39.34] & +36.69 [30.06, 43.34] &
+45.13 [38.60, 51.64] & +50.71 [43.60, 57.35] \\
2Wiki & +34.51 [26.06, 42.96] & +38.15 [29.83, 46.46] &
+48.82 [40.95, 56.78] & +50.70 [42.25, 59.15] \\
HotpotQA & +27.91 [13.95, 41.86] & +34.90 [21.38, 48.96] &
+42.94 [29.45, 56.51] & +55.81 [41.86, 69.77] \\
MuSiQue & +26.92 [7.69, 46.15] & +31.70 [14.10, 50.63] &
+28.56 [10.76, 47.41] & +42.31 [23.08, 61.54] \\
\bottomrule
\end{tabular}
\caption{Paired replay outcomes on the frozen 211-trajectory write-query subset
(20,000 bootstrap resamples).}
\label{tab:s-prefix-replay-deltas}

\small
\setlength{\tabcolsep}{5pt}
\begin{tabular}{@{}lrrc@{}}
\toprule
Metric & Visible mean & Masked mean & \(\Delta\) [95\% CI] \\
\midrule
Actions & 7.18 & 10.82 & -3.64 [-3.94, -3.32] \\
Graph queries & 1.00 & 6.74 & -5.74 [-6.09, -5.38] \\
Text-retrieval calls & 2.09 & 1.09 & +1.00 [0.99, 1.00] \\
Source reads & 1.98 & 1.12 & +0.85 [0.81, 0.90] \\
Exposed source tokens & 491.61 & 262.05 & +229.56 [224.11, 234.77] \\
Response tokens & 2079.45 & 2126.13 & -46.68 [-91.01, -0.14] \\
\bottomrule
\end{tabular}
\caption{Behavioral effects of retaining the written relation in the
prefix-fixed replay. Deltas are Visible minus Masked.}
\label{tab:s-prefix-replay-behavior}
\end{table}

We replayed each trajectory through the first successful write and the
next graph query. At that query we either kept the written relation visible
or hid it. Both branches started from the same transcript, Evidence Ledger,
other edges, and remaining budget. The model and decoding settings were
identical. We then let the policy generate each continuation independently.

In all 211 pairs, only the visible branch returned the written edge.
We ran both branches on the same H800. The visible branch matched the
original H20 run in 208 cases. Only one of the three differences affected
the final answer.

The next search decision differed in 99.53\% of pairs (95\% CI
[98.58, 100.00]), subsequent reads in 96.68\% [93.84, 99.05], and the
final answer in 61.14\% [54.50, 67.77]. With the edge visible, the
policy made more source searches and fewer graph queries
(Table~\ref{tab:s-prefix-replay-behavior}). These estimates apply to
trajectories in which the policy wrote a relation and later queried the graph.

\clearpage

\subsection{Complete-Policy Training-Seed Stability}

We trained the full policy with three seeds using the same Stage A data
as the matched ablations (Table~\ref{tab:s-three-seed}). The primary run
in Table~\ref{tab:main-answer-results} is excluded from these averages.

\begin{table}[!htbp]
\centering
\small
\setlength{\tabcolsep}{5pt}
\begin{tabular}{@{}lrrrr@{}}
\toprule
Scope & EM & F1 & \(Q_{\mathrm{src}}\) & Support \\
\midrule
Overall & \(44.33\pm3.44\) & \(52.67\pm2.58\) & \(43.49\pm1.98\) & \(68.00\pm2.18\) \\
2Wiki & \(64.33\pm4.86\) & \(69.48\pm4.40\) & \(61.01\pm3.69\) & \(79.00\pm1.00\) \\
HotpotQA & \(38.33\pm4.37\) & \(49.21\pm3.46\) & \(42.84\pm2.64\) & \(72.50\pm1.32\) \\
MuSiQue & \(30.33\pm2.75\) & \(39.32\pm1.70\) & \(26.63\pm1.27\) & \(52.50\pm5.77\) \\
\bottomrule
\end{tabular}
\caption{Complete-policy mean and sample standard deviation over training seeds
42, 43, and 44.}
\label{tab:s-three-seed}
\end{table}

\subsection{Budget Sensitivity Sweep}

Table~\ref{tab:s-e6b-budget-sweep} varies the retrieval and context budgets.
The default setting in this sweep scored 52.53 F1. We compare the other
settings with this run. Tokens measure the source context shown to the policy.

\begin{table}[!htbp]
\centering
\small
\setlength{\tabcolsep}{3.5pt}
\begin{tabular}{lrrrrrr}
\toprule
Setting & EM & F1 & \(Q_{\mathrm{src}}\) & Support & Retrieved & Tokens \\
\midrule
Default anchor & 44.00 & 52.53 & 42.31 & \textbf{66.00} & 8.89 & 480.1 \\
Low top-\(k\) & \textbf{44.67} & \textbf{53.28} & 42.64 & 64.00 & \textbf{6.88} & \textbf{368.0} \\
High top-\(k\) & 44.50 & 53.10 & \textbf{42.77} & 64.67 & 11.87 & 638.7 \\
Short budget & 43.50 & 51.76 & 42.09 & 64.33 & 8.86 & 477.9 \\
Long budget & 44.00 & 52.59 & 42.41 & \textbf{66.00} & 8.89 & 480.7 \\
\bottomrule
\end{tabular}
\caption{Budget sensitivity sweep for GraphWrite-RL on the frozen 600-example
held-out split.}
\label{tab:s-e6b-budget-sweep}
\end{table}

\subsection{Efficiency and Behavior Proxies}

Table~\ref{tab:s-efficiency-full} reports mean retrieval calls (source
searches plus graph queries) and mean source tokens shown per question.
We divide F1 by the unrounded token count in thousands to obtain F1/1kTok.
Table~\ref{tab:e6a-efficiency} also gives the results for KGEIR.

\begin{table}[!htbp]
\centering
\small
\setlength{\tabcolsep}{4pt}
\begin{tabular}{lrrrr}
\toprule
Method & F1 & Calls & Tokens & F1/1kTok \\
\midrule
GraphWrite-RL & \textbf{54.13} & 2.37 & 478.9 & \textbf{113.03} \\
NaiveGeneration & 17.11 & 0.00 & 0.0 & -- \\
NaiveRAG & 24.33 & 1.00 & 479.9 & 50.69 \\
StandardRAG & 23.25 & 2.00 & 545.9 & 42.59 \\
LightRAG & 31.07 & 2.00 & 907.8 & 34.22 \\
PathRAG & 17.50 & 2.00 & 961.4 & 18.21 \\
HyperGraphRAG & 17.97 & 2.00 & 644.9 & 27.86 \\
GraphRAG-R1 & 45.58 & 2.07 & 1160.8 & 39.27 \\
Search-R1 & 43.90 & 2.18 & \textbf{456.6} & 96.15 \\
\bottomrule
\end{tabular}
\caption{Efficiency and behavior proxies for the listed methods on the
frozen 600-example held-out split. NaiveGeneration issues no retrieval calls, so its F1/1kTok is undefined.}
\label{tab:s-efficiency-full}
\end{table}

\clearpage
\subsection{Action-Cost Comparison}

The full policy penalizes each trajectory by \(0.05\,T/T_{\max}\),
where \(T_{\max}=12\). D6 sets this penalty to zero.
Tables~\ref{tab:s-cost-overall} and \ref{tab:s-cost-by-dataset} report
paired differences, calculated as the full policy minus D6. The full
policy used fewer actions, graph queries, and writes. Its lexical support
rate was 3.33 percentage points lower. The paired intervals for EM, F1,
and \(Q_{\mathrm{src}}\) include zero.

\begin{table}[!htbp]
\centering
\small
\setlength{\tabcolsep}{4pt}
\begin{tabular}{@{}lrrc@{}}
\toprule
Metric & With Cost & No Cost & Difference [95\% CI] \\
\midrule
EM & 45.33 & 45.17 & +0.17 [-2.17, 2.50] \\
F1 & 53.29 & 53.36 & -0.07 [-2.26, 2.14] \\
\(Q_{\mathrm{src}}\) & 44.06 & 44.95 & -0.89 [-3.12, 1.33] \\
Source support & 65.50 & 68.83 & -3.33 [-6.33, -0.33] \\
Actions & 5.700 & 5.758 & -0.058 [-0.108, -0.013] \\
Graph queries & 0.335 & 0.392 & -0.057 [-0.097, -0.025] \\
Writes & 0.333 & 0.358 & -0.025 [-0.040, -0.012] \\
Source reads & 2.000 & 1.977 & +0.023 [0.007, 0.040] \\
Source tokens & 482.8 & 480.0 & +2.8 [-1.1, 6.7] \\
Response tokens & 2055.0 & 2059.2 & -4.2 [-16.4, 7.6] \\
\bottomrule
\end{tabular}
\caption{Paired results with and without the action cost on the same 600 questions.}
\label{tab:s-cost-overall}
\end{table}

\begin{table}[!htbp]
\centering
\small
\setlength{\tabcolsep}{3.0pt}
\begin{tabular}{@{}lccccc@{}}
\toprule
Scope & \(\Delta\)F1 [95\% CI] & \(\Delta\)Support [95\% CI] &
\(\Delta\)Actions [95\% CI] & \(\Delta\)Graph queries [95\% CI] &
\(\Delta\)Writes [95\% CI] \\
\midrule
Overall & -0.07 [-2.26, 2.14] & -3.33 [-6.33, -0.33] &
-0.058 [-0.108, -0.013] & -0.057 [-0.097, -0.025] & -0.025 [-0.040, -0.012] \\
2Wiki & +1.76 [-1.52, 5.21] & -0.50 [-4.00, 3.00] &
-0.055 [-0.165, 0.040] & -0.070 [-0.185, 0.010] & +0.005 [-0.010, 0.025] \\
HotpotQA & +0.13 [-3.92, 4.29] & -3.00 [-8.00, 2.00] &
-0.060 [-0.125, 0.000] & -0.050 [-0.080, -0.025] & -0.035 [-0.060, -0.010] \\
MuSiQue & -2.09 [-6.07, 1.92] & -6.50 [-13.00, 0.00] &
-0.060 [-0.145, 0.015] & -0.050 [-0.080, -0.020] & -0.045 [-0.075, -0.020] \\
\bottomrule
\end{tabular}
\caption{Overall and per-dataset paired effects of the action-cost term.}
\label{tab:s-cost-by-dataset}
\end{table}

\FloatBarrier
\subsection{Qualitative Diagnostic Taxonomy}

Table~\ref{tab:s-e6c-taxonomy} breaks down the primary policy's 600
answers. The categories overlap. For example, a trajectory can use the graph
and produce an exact answer. Of 272 exact answers, 224 had lexical support
in the cited passages. The remaining 48 (8.00\% of all questions) were
ineligible for positive reward.

\begin{table}[!htbp]
\centering
\small
\setlength{\tabcolsep}{5.0pt}
\begin{tabular}{@{}lrr@{\hspace{2.2em}}lrr@{}}
\toprule
Diagnostic category & Count & Rate & Diagnostic category & Count & Rate \\
\midrule
Exact + source-supported & 224 & 37.33 & Graph control + supported answer & 124 & 20.67 \\
Exact, unsupported & 48 & 8.00 & Answer overlap, unsupported & 80 & 13.33 \\
Partial/exact source-supported & 295 & 49.17 & Zero F1, support retrieved & 176 & 29.33 \\
Graph control used & 204 & 34.00 & Zero F1, no retrieved support & 49 & 8.17 \\
Source-admissibility violation & 2 & 0.33 & & & \\
\bottomrule
\end{tabular}
\caption{Qualitative diagnostic taxonomy for GraphWrite-RL on the frozen
600-example held-out split.}
\label{tab:s-e6c-taxonomy}
\end{table}

\clearpage
\subsection{Additional Diagnostic and Cost-Control Results}

Tables~\ref{tab:s-additional-quality} and \ref{tab:s-additional-behavior}
report results for the legacy diagnostic (D3) and the policy trained
without the action cost (D6). D3 disables both writes and graph queries.

For each metric we subtract the D3 score from the matched full policy's
score in Table~\ref{tab:e2-ablation}. For example, the F1 difference is
\(53.29-53.70=-0.41\) points (95\% CI \([-3.12,2.27]\)).
EM differed by \(-0.17\) points \([-3.00,2.67]\) and
\(Q_{\mathrm{src}}\) by \(-0.84\) points \([-3.41,1.71]\).
Lexical support differed by \(-3.17\) percentage points \([-6.33,0.00]\).
All four paired 95\% intervals include zero.

\begin{table}[!htbp]
\centering
\small
\setlength{\tabcolsep}{4.5pt}
\begin{tabular}{@{}llrrrrr@{}}
\toprule
Condition & Scope & EM & F1 & \(Q_{\mathrm{src}}\) & Support & Violation \\
\midrule
Legacy no intervention & Overall & 45.50 & 53.70 & 44.90 & 68.67 & 0.00 \\
 & 2Wiki & 62.50 & 68.09 & 59.45 & 78.00 & 0.00 \\
 & HotpotQA & 41.00 & 51.56 & 45.49 & 75.00 & 0.00 \\
 & MuSiQue & 33.00 & 41.45 & 29.77 & 53.00 & 0.00 \\
\midrule
No action-cost term & Overall & 45.17 & 53.36 & 44.95 & 68.83 & 0.00 \\
 & 2Wiki & 62.00 & 67.90 & 60.60 & 78.50 & 0.00 \\
 & HotpotQA & 42.00 & 52.26 & 46.49 & 75.00 & 0.00 \\
 & MuSiQue & 31.50 & 39.92 & 27.77 & 53.00 & 0.00 \\
\bottomrule
\end{tabular}
\caption{Absolute answer-quality and source-diagnostic results for the legacy
no-intervention diagnostic and the no-action-cost control. Each dataset row
contains 200 held-out examples; Overall contains all 600.}
\label{tab:s-additional-quality}
\end{table}

\begin{table}[!htbp]
\centering
\small
\setlength{\tabcolsep}{4.0pt}
\begin{tabular}{@{}llrrrrr@{}}
\toprule
Condition & Scope & Text calls & Graph queries & Writes &
Source tokens & Response tokens \\
\midrule
Legacy no intervention & Overall & 2.00 & 0.00 & 0.00 & 465.8 & 1504.7 \\
 & 2Wiki & 2.00 & 0.00 & 0.00 & 432.7 & 1380.7 \\
 & HotpotQA & 2.00 & 0.00 & 0.00 & 480.3 & 1385.7 \\
 & MuSiQue & 2.00 & 0.00 & 0.00 & 484.3 & 1747.8 \\
\midrule
No action-cost term & Overall & 2.03 & 0.39 & 0.36 & 480.0 & 2059.2 \\
 & 2Wiki & 2.06 & 0.79 & 0.71 & 459.5 & 1988.6 \\
 & HotpotQA & 2.02 & 0.23 & 0.22 & 487.7 & 1906.2 \\
 & MuSiQue & 2.02 & 0.15 & 0.14 & 492.7 & 2282.8 \\
\bottomrule
\end{tabular}
\caption{Mean action and token counts per trajectory for the two
conditions in Table~\ref{tab:s-additional-quality}.}
\label{tab:s-additional-behavior}
\end{table}

\subsection{GRPO Advantage Decomposition}

Effective graph credit is the bonus that enters the final reward after
applying the stage weight and terminal checks. Even when a rollout
completes the retrieval loop (\(B_{\mathrm{graph}}=1\)), it earns no
bonus if it fails those checks.

We subtracted this bonus from each recorded reward and recomputed the
advantages within each group of four rollouts. For the full policy,
effective graph credit varied within 3.22\% of groups. Removing it
changed the ranking in 0.38\% of groups (Table~\ref{tab:s-advantage-decomp}).
Table~\ref{tab:e2-ablation} reports the separate experiment in which we
retrained the policy without the bonus.

\begin{table}[!htbp]
\centering
\small
\setlength{\tabcolsep}{3.5pt}
\begin{tabular}{@{}llrrrrrr@{}}
\toprule
Condition & Stage & Groups & Effective credit varies & Rank flip &
Sign flip & SD ratio & Spearman \(\rho\) \\
\midrule
GraphWrite-RL & B & 800 & 4.13\% & 0.38\% & 0.000\% & 0.1611 & 0.3529 \\
GraphWrite-RL & C & 2,400 & 2.92\% & 0.38\% & 0.063\% & 0.0509 & 0.2872 \\
GraphWrite-RL & Combined & 3,200 & 3.22\% & 0.38\% & 0.047\% & 0.0978 & 0.3071 \\
Queryable writes, no auxiliary graph credit & B & 800 & 0.00\% & 0.00\% & 0.000\% & 0.0000 & -- \\
Queryable writes, no auxiliary graph credit & C & 2,400 & 0.00\% & 0.00\% & 0.000\% & 0.0000 & -- \\
Queryable writes, no auxiliary graph credit & Combined & 3,200 & 0.00\% & 0.00\% & 0.000\% & 0.0000 & -- \\
\bottomrule
\end{tabular}
\caption{Variation in effective graph credit and its effect on GRPO
advantages. Rank flip is the percentage of groups whose ordering changed
when we removed the bonus. Sign flip is the percentage of rollouts whose
advantage changed sign. We center effective graph
credit and \(Q_{\mathrm{src}}\) within each group and report the ratio of
their standard deviations (credit over \(Q_{\mathrm{src}}\)) and their
Spearman correlation.}
\label{tab:s-advantage-decomp}
\end{table}

\clearpage
\subsection{Paired Bootstrap Intervals for the Main Comparison}

We compared the primary policy in Table~\ref{tab:main-answer-results} with
each baseline using 20,000 paired bootstrap resamples of the 600 held-out
questions (seed 20260717). Table~\ref{tab:s-bootstrap-ci} gives the EM and
F1 differences. The main paper reports the F1 interval for KGEIR.
Tables~\ref{tab:s-mechanism-answer-ci} and~\ref{tab:s-mechanism-source-ci}
use the separately trained full policy from Table~\ref{tab:e2-ablation}.

\begin{table}[!htbp]
\centering
\small
\setlength{\tabcolsep}{4pt}
\begin{tabular}{lcc}
\toprule
Comparison & \(\Delta\)EM [95\% CI] & \(\Delta\)F1 [95\% CI] \\
\midrule
vs.\ NaiveGeneration & +33.67 [29.50, 38.00] & +37.02 [32.93, 41.07] \\
vs.\ NaiveRAG & +27.83 [23.50, 32.17] & +29.80 [25.61, 33.93] \\
vs.\ StandardRAG & +28.17 [23.83, 32.50] & +30.89 [26.54, 35.15] \\
vs.\ LightRAG & +22.17 [17.33, 26.83] & +23.07 [18.39, 27.65] \\
vs.\ PathRAG & +33.83 [29.33, 38.33] & +36.63 [32.29, 40.87] \\
vs.\ HyperGraphRAG & +33.33 [29.00, 37.67] & +36.17 [31.88, 40.53] \\
vs.\ GraphRAG-R1 & +7.67 [3.11, 12.23] & +8.55 [4.91, 12.29] \\
vs.\ Search-R1 & +9.17 [4.67, 13.67] & +10.23 [5.77, 14.57] \\
\bottomrule
\end{tabular}
\caption{Paired bootstrap 95\% confidence intervals for the cross-method
GraphWrite-RL advantage (ours minus comparator, in points) over the 600
held-out examples.}
\label{tab:s-bootstrap-ci}
\end{table}

\FloatBarrier

\begingroup
\renewcommand{\refname}{Supplement References}

\endgroup

\end{document}